\documentclass[a4paper,fleqn]{cas-sc}

\usepackage[numbers]{natbib}

\usepackage[utf8]{inputenc} 
\usepackage[T1]{fontenc}    
\usepackage{url}            
\usepackage{booktabs}       
\usepackage{nicefrac}       
\usepackage{microtype}      
\usepackage{graphicx}
\usepackage{doi}
\usepackage{comment}
\usepackage{caption}
\usepackage{subcaption}
\usepackage{bbm}
\usepackage{xcolor}
\usepackage{textcomp}
\usepackage{lineno}

\usepackage{multirow}
\usepackage{algorithm}
\usepackage{algpseudocode}

\usepackage{textcomp}

\usepackage{amsmath} 
\usepackage{amsfonts}       
\usepackage{amssymb}
\usepackage{amsthm}

\usepackage[acronym]{glossaries}
\newacronym{cp}{CP}{conformal prediction}
\newacronym{cv}{CV}{cross-validation}
\newacronym{fea}{FEA}{finite element analysis}
\newacronym[longplural=Gaussian processes]{gp}{GP}{Gaussian process}
\newacronym{iid}{iid}{independent and identically distributed}
\newacronym{ipm}{IPM}{interior permanent magnet}
\newacronym{kpi}{KPI}{key performance indicator}
\newacronym{lar}{LAR}{least angle regression}
\newacronym{loo}{LOO}{leave-one-out}
\newacronym{ml}{ML}{machine learning}
\newacronym{pdf}{PDF}{probability density function}
\newacronym{rmse}{RMSE}{root mean square error}
\newacronym{uq}{UQ}{uncertainty quantification}

\newtheorem{proposition}{Proposition}
\newproof{pf}{Proof}

\makeatletter
\AddToHook{shipout/lastpage}{\write\@auxout{\string\csxdef{lastpage}{\thepage}}}
\makeatother

\begin{document}
\let\WriteBookmarks\relax
\def\floatpagepagefraction{1}
\def\textpagefraction{.001}

\shorttitle{Cross-conformal GP regression with locally adaptive prediction intervals for reliable data-driven e-motor design}
\shortauthors{D. Loukrezis}

\title [mode = title]{Cross-conformal Gaussian process regression with locally adaptive prediction intervals for reliable data-driven electric motor design}

\author[1]{Dimitrios Loukrezis}[orcid=0000-0003-1264-1182]
\cormark[1]
\ead{d.loukrezis@cwi.nl}
\credit{Conceptualization, Methodology, Software, Validation, Formal Analysis, Investigation, Writing - Original Draft, Writing - Review \& Editing}

\cortext[cor1]{Corresponding author}

\affiliation[1]{
	organization={Centrum Wiskunde \& Informatica, Scientific Computing},
	addressline={Science Park 123}, 
	city={1098~XG Amsterdam},
	country={The Netherlands}}

\begin{abstract}
Surrogate models replace expensive simulations in electric motor design, making their predictive uncertainty a reliability concern.
This work combines Gaussian process (GP) regression with cross-conformal prediction based on the CV+ method, including its jackknife+ specialization, which guarantees distribution-free, finite-sample coverage while using all data for training and calibration.
For locally adaptive intervals, nonconformity scores are normalized by either the GP predictive standard deviation or a learned scale function trained on nested cross-validation residuals.
The coverage guarantee holds for hyperparameters estimated either independently of the training data, which enables closed-form fold-out expressions but reserves part of the data for tuning, or per fold, which is tractable only for CV+ with few folds.
We prove that, for independently estimated hyperparameters and studentized residuals, jackknife+ coincides with full conformal prediction, improving its coverage guarantee.
Applied to data-driven modeling and design screening of traction motors, cross-conformal intervals empirically attain the target coverage in both guarantee-preserving settings, whereas GP credible intervals undercover.
Given a few hundred training designs and refitted hyperparameters, the learned scale function yields substantially more efficient intervals and improved local coverage.
In design screening, it typically reduces either wrong admissions or undecided designs, compared with GP credible intervals and standard-deviation scaling.
\end{abstract}


\maketitle


\section{Introduction}
\label{sec:intro}
The design of electric motors is a complex multiphysics problem, in which every candidate design must be assessed for its electromagnetic, thermal, and mechanical behavior~\cite{ortega2023high, praslicka2023computationally}.
Each assessment typically involves one or more \gls{fea} model runs, which may render design exploration tasks prohibitively expensive. 
To alleviate this computational bottleneck, data-driven surrogate models trained on design datasets are nowadays routinely used~\cite{cheng2024review}.
However, once a surrogate model is used for design decisions, its prediction uncertainty becomes a reliability concern, as a wrongly admitted design carries the risk of failure, while an overly cautious surrogate might discard feasible designs. 
\Gls{uq} in electric machine design has traditionally addressed different questions, focusing predominantly on the propagation of manufacturing and material uncertainties through the machine model~\cite{galetzka2019multilevel, beltran2020uncertainty, liang2024sensitivity, partovizadeh2025fourier}.
The uncertainty of the data-driven surrogate itself, which determines whether surrogate-based design decisions can be trusted, has received far less attention.

\Gls{gp} regression~\cite{rasmussen2005gaussian, santner2018design} is a natural candidate for this task, since the resulting surrogate provides a predictive mean together with a predictive variance. 
\Gls{gp} regression has been used extensively in electric machine design, predominantly for optimization~\cite{huber2023multi, zhang2024improved, chen2025uncertainty, rossmann2025generic, rossmann2025global}. 
In this context, another important advantage of \gls{gp} regression is the ability to reach a sufficient surrogate model accuracy with comparatively few training data, as engineering design settings are typically data-scarce.
In reliability engineering, the predictive variance of a \gls{gp} underpins active learning methods that classify candidate points as safe, failed, or uncertain with respect to a limit state~\cite{bichon2008efficient, echard2011akmcs, bect2012sequential, moustapha2022active}, as well as the estimation of feasible sets~\cite{chevalier2014fast, azzimonti2021adaptive}.
However, \gls{gp} credible intervals are model-dependent and can be over- or underconfident for misspecified \gls{gp} models~\cite{bachoc2013cross, karvonen2020maximum}.
Corrections within the \gls{gp} framework, such as robust or coverage-oriented hyperparameter estimation~\cite{acharki2023robust, marrel2024new}, improve interval calibration empirically, but remain tied to the model assumptions and provide no validity guarantees.

\Gls{cp} offers an alternative, model-agnostic route to predictive \gls{uq}~\cite{vovk2005algorithmic, angelopoulos2023gentle, fontana2023conformal}. 
Under the sole assumption of exchangeable data, \gls{cp} complements the point predictions of a data-driven model with prediction sets (intervals in regression), which guarantee finite-sample marginal coverage without distributional assumptions. 
Marginal coverage means that the prediction interval contains the true output with a prescribed probability on average.
Given a miscoverage or significance level $\alpha \in \left(0,1\right)$, the $1-\alpha$ marginal coverage can be guaranteed by the full \gls{cp} method~\cite{vovk2005algorithmic}, which however requires refitting the model for every candidate output at every test point and is in general intractable. 
Split \gls{cp}~\cite{lei2018distribution} provides the same coverage guarantee by using disjoint datasets for model training and prediction interval calibration, thereby sacrificing part of the available data that cannot be used for model training. 
Cross-conformal methods~\cite{vovk2015cross, vovk2018cross}, in particular the jackknife+ (J+) variant and its $K$-fold \gls{cv}-based generalization CV+~\cite{barber2021predictive}, use every training point for both model training and interval calibration, at the cost of a reduced coverage guarantee, i.e., $1-2\alpha$ minus a small finite-sample correction for CV+.

Since \gls{cp} cannot guarantee conditional coverage in the distribution-free setting~\cite{vovk2012conditional, barber2021limits}, the practical goal is local adaptivity, i.e., intervals that adapt to the surrogate's prediction error, becoming wider where the surrogate is inaccurate, respectively narrower where it is accurate. 
One common way to construct locally adaptive prediction intervals is to normalize the nonconformity score, which is the metric that quantifies the discrepancy between the model's prediction and the true target, by a scale function that estimates the local prediction uncertainty~\cite{lei2018distribution, kato2023review}.
This scale function is usually provided by an auxiliary model trained on the residuals of the base regression model, as has been done for split \gls{cp}~\cite{papadopoulos2011reliable, lei2018distribution}, cross-\gls{cp}~\cite{wang2018fast, wang2023probabilistic, loukrezis2026locally}, and a hybrid split-J+ variant~\cite{deutschmann2024adaptive}. 
Notably, cross-\gls{cp} coverage guarantees extend to normalized scores only if each fold-out model and the corresponding scale function depend on the corresponding fold-out training dataset only~\cite{gupta2022nested}.
For \glspl{gp} in particular, a scale function is directly available in the form of the predictive standard deviation~$\widehat{\sigma}$. 
Papadopoulos~\cite{papadopoulos2024guaranteed} proposed a full \gls{cp} method for \gls{gp} regression with $\widehat{\sigma}$-normalized (i.e., studentized) \gls{loo} residuals as nonconformity scores, while Jaber et al.~\cite{jaber2025conformal} used the same idea to combine \gls{gp} regression with J+.
Pion and Vazquez~\cite{pion2024gaussian, pion2025design} compared these two approaches for
\gls{gp} interpolation and distribution calibration, while J+ with studentized nonconformity scores has recently been embedded into an active learning method for structural reliability analysis~\cite{jaber2026akmcs}.

These prior works on \gls{cp} for \gls{gp} regression in fact motivate this paper, which aims to address certain limitations. 
First, $\widehat{\sigma}$ is a product of the \gls{gp} model and depends on its training, including hyperparameter estimation, and therefore inherits any misspecification or miscalibration. 
At the same time, the combination of \gls{gp} regression with a scale function learned from the residuals of the base prediction model has not been considered so far, at least to our knowledge.
Second, full \gls{cp} and J+ based on studentized \gls{loo} residuals become computationally tractable by using known closed-form expressions for \gls{loo} \gls{gp} residuals and predictions~\cite{dubrule1983cross, ginsbourger2025fast} to avoid repeated model training.
However, these expressions assume fixed \gls{gp} hyperparameters, which requires reserving part of the available data only for hyperparameter estimation and may be undesirable in a small-data setting. 
Estimating the hyperparameters on the full training dataset before the fold-out models are formed voids the coverage guarantee, as the held-out outputs influence their own fold-out model. 
This is analogous to the bias incurred when model tuning precedes \gls{cv}~\cite{varma2006bias}. 
The guarantee can be preserved if all fold-out models are trained explicitly~\cite{gupta2022nested}, including fold-out hyperparameter estimation, which however renders both full \gls{cp} and J+ computationally impractical, if not altogether intractable.
In this case, CV+ remains a viable option for a moderate number of folds $K$, however, to our knowledge, this option has not been considered so far.

In view of the aforementioned limitations, we formulate a CV+ \gls{cp} framework for \gls{gp} regression that uses a learned scale function, here denoted by $\widehat{\eta}$, for nonconformity score normalization, in addition to the unnormalized and $\widehat{\sigma}$-normalized scores used in prior work. 
In all cases, the J+ variant follows from CV+ by setting the number of folds $K$ equal to the size of the training dataset.
The learned scale function is based on an auxiliary \gls{gp} model trained on log-transformed, nested (double-fold-out) \gls{cv} residuals, such that the coverage guarantee is preserved.
We distinguish three hyperparameter estimation settings, namely, hyperparameters estimated independently of the training data, refitted per fold, or estimated on the full training dataset. 
Only the first two retain the finite-sample coverage guarantees, at the cost of either reducing the data available for model training (independent setting), or incurring additional, per-fold hyperparameter estimations (refitted setting). 
For fixed hyperparameters, i.e., in the independent and full-data settings, we extend the known closed-form fold-out expressions~\cite{dubrule1983cross,ginsbourger2025fast} to nested \gls{cv} residuals and to the fold-out predictions of the auxiliary \gls{gp}, such that all prediction intervals are obtained at a cost of the same order as training a single \gls{gp} model.
In addition, we prove that, for independently estimated hyperparameters, the prediction interval of J+ with $\widehat{\sigma}$-normalized \gls{loo} residuals as nonconformity scores coincides with the full \gls{cp} set of Papadopoulos~\cite{papadopoulos2024guaranteed}. 
Therefore, the J+/$\widehat{\sigma}$ variant guarantees the nominal coverage $1-\alpha$ instead of the standard $1-2\alpha$ of J+ (see Proposition~\ref{prop:jplus-fullcp} and its proof in Appendix~\ref{app:equivalence}).

The locally adaptive cross-conformal \gls{gp} regression variants that result from the suggested framework are employed for data-driven modeling and design screening of electric motors. 
To that end, we employ the publicly available Galileo Ferraris contest dataset~\cite{ferrari2025multiphysics, solimene2025galileo, ferrari2025dataset}, comprising three interior permanent magnet traction motors, each with eight design variables. 
The target output is the rotor's von Mises equivalent stress, which poses a primary feasibility constraint, since a violation of its limit value compromises the structural integrity of the motor~\cite{lovelace2004mechanical}.
Each variant is first tested in terms of computational cost, empirical coverage, and prediction interval efficiency.
Subsequently, the cross-conformal surrogates are used to classify motor designs as feasible, infeasible, or undecided, based on the limit value of the von Mises stress and their prediction intervals.
Undecided designs are the ones where the limit falls within the interval, thus warranting a \gls{fea} simulation for a final decision.
Local adaptivity is particularly important for design screening, as intervals that are not adapted to the local prediction error will either undercover the region around the stress limit, thus wrongly labeling designs as feasible or infeasible, or overcover the same region, thus yielding more undecided designs and \gls{fea} simulations than necessary.
In all cases we consider different target coverages and training dataset sizes, always remaining in a small-data setting.
The effect of the different hyperparameter estimation settings is also analyzed.
For comparison, we also consider the \gls{gp} credible intervals, which are found to undercover, particularly for small training datasets and small significance levels, and most severely where the surrogate error is the largest.

The remainder of this paper is organized as follows. 
Section~\ref{sec:cross-cp} recalls cross-conformal regression, focusing on CV+ and J+. 
Section~\ref{sec:gpr} summarizes \gls{gp} regression. 
Section~\ref{sec:la-cp-gpr} presents the locally adaptive cross-conformal \gls{gp} regression framework developed in this work, including the scale functions, the closed-form fold-out expressions, the hyperparameter settings, and the resulting algorithm and its computational cost. 
Section~\ref{sec:galfer} applies the methods to the Galileo Ferraris motors, assessing accuracy and cost, coverage and efficiency, and design screening. Section~\ref{sec:conclusion} summarizes the findings and concludes the paper. Appendix~\ref{app:equivalence} contains the proof of the equivalence
between J+ and full \gls{cp} with $\widehat{\sigma}$-normalized nonconformity scores, while Appendices~\ref{app:motorBC} and~\ref{app:screeningB} report additional numerical results concerning coverage and design screening, respectively.

\section{Cross-conformal regression}
\label{sec:cross-cp}
\subsection{Conformal prediction preliminaries}
\label{sec:cross-cp-prelim}
Let $\widehat{\mu}$ denote a regression model trained on a dataset $\mathcal{D}_{\text{train}} = \left\{\left(\mathbf{x}^{(m)}, y^{(m)}\right)\right\}_{m=1}^M$ with inputs $\mathbf{x}^{(m)} \in \mathbb{R}^d$ and scalar\footnote{Multidimensional outputs require special handling~\cite{dheur2025unified} and are out of scope.} outputs $y^{(m)} \in \mathbb{R}$.
Given a significance level $\alpha \in (0,1)$, \gls{cp}~\cite{vovk2005algorithmic} complements the prediction $\widehat{\mu}(\mathbf{x}^*)$ at a test input $\mathbf{x}^*$ with an interval $\widehat{C}_{1-\alpha}(\mathbf{x}^*)$ that contains (\emph{covers}) the true output $y^*$ with probability
\begin{equation}
	\label{eq:coverage-condition}
	\mathbb{P}\left\{y^* \in \widehat{C}_{1-\alpha}\left(\mathbf{x}^*\right)\right\} \geq 1 - \alpha.
\end{equation}
The probability is taken jointly over the data used to construct (\emph{calibrate}) the interval and the test point, such that \eqref{eq:coverage-condition} holds on average over test inputs, but not necessarily for a given $\mathbf{x}^*$.
The coverage is therefore \emph{marginal}, whereas conditional coverage cannot be guaranteed in the distribution-free setting~\cite{vovk2012conditional, barber2021limits}.
The only distributional assumption is that the calibration and test data are \emph{exchangeable}, i.e., their joint distribution is invariant to sample permutations. 
For example, exchangeability holds for data points sampled independently from the same distribution over the input space.
If the training data are used also for calibration, as in the cross-\gls{cp} methods presented next, the training algorithm must additionally be \emph{symmetric}, i.e., invariant to permutations of the training data~\cite{barber2021predictive}.
The \gls{cp} interval is constructed from \emph{nonconformity scores}, which measure the discrepancy between observed outputs and model predictions on the calibration data. 
In regression settings, the nonconformity measure is typically based on the absolute residual $|y - \widehat{\mu}(\mathbf{x})|$~\cite{kato2023review}.

\subsection{Cross-validation-based conformal prediction}
\label{sec:cv-cp}
Cross-conformal methods~\cite{vovk2015cross, barber2021predictive} rely on \gls{cv}, such that every data point is used for both training and calibration, which is essential in small-data settings, e.g., when data generation is computationally expensive.
The training dataset is split into $K$ disjoint folds $\mathcal{D}_1, \dots, \mathcal{D}_K$ of equal size and a model $\widehat{\mu}_{-k}$ is trained on $\mathcal{D}_{-k} = \mathcal{D}_{\text{train}} \setminus \mathcal{D}_k$ for each fold.
Given a strictly positive scale function $u_{-k}$ constructed together with $\widehat{\mu}_{-k}$ (see Section~\ref{sec:score-normalization}), the nonconformity scores are the normalized \gls{cv} residuals
\begin{equation}
	\label{eq:cv-scores}
	s_m = \frac{\left| y^{(m)} - \widehat{\mu}_{-k(m)}\left(\mathbf{x}^{(m)}\right) \right|}{u_{-k(m)}\left(\mathbf{x}^{(m)}\right)}, \quad m = 1, \dots, M,
\end{equation}
where $k(m)$ indicates that $\left(\mathbf{x}^{(m)}, y^{(m)}\right) \in \mathcal{D}_k$. 
The standard absolute \gls{cv} residuals are recovered with $u_{-k} \equiv 1$.

Let $\widehat{q}^+_{1-\alpha}\left(\left\{v_m\right\}_{m=1}^M\right)$ denote the empirical $(1-\alpha)$-quantile of a set of scalars $\left\{v_m\right\}_{m=1}^M$, equivalently, the $\lceil (1-\alpha)(M+1) \rceil$-th smallest $v_m$ value.
Assuming $\alpha \geq 1/(M+1)$, the naive \gls{cv} interval~\cite{lei2018distribution} is obtained as
\begin{align}
	\label{eq:naive-cv-interval}
	\widehat{C}_{1-\alpha}(\mathbf{x}^*) = 
	\left[ \widehat{\mu}(\mathbf{x}^*) \pm \widehat{q}^+_{1-\alpha}\left(\left\{s_m\right\}_{m=1}^M\right) u(\mathbf{x}^*) \right],
\end{align}
where $\widehat{\mu}$ and $u$ are trained on the full dataset $\mathcal{D}_{\text{train}}$.
For $K=M$, the jackknife interval is obtained from \eqref{eq:naive-cv-interval}, where the nonconformity scores~\eqref{eq:cv-scores} become (normalized) \gls{loo} residuals.
However, the naive \gls{cv} or jackknife intervals have no finite-sample coverage guarantee~\cite{barber2021predictive}.

In contrast, the CV+ variant~\cite{barber2021predictive} of the method yields the interval
\begin{align}
	\label{eq:cvplus-interval}
	\widehat{C}_{1-\alpha}(\mathbf{x}^*) = \left[ \widehat{q}^-_\alpha \left(\left\{ \widehat{\mu}_{-k(m)}(\mathbf{x}^*) - s_m\, u_{-k(m)}(\mathbf{x}^*) \right\}_{m=1}^M \right),
	\widehat{q}^+_{1-\alpha} \left( \left\{ \widehat{\mu}_{-k(m)}(\mathbf{x}^*) + s_m\, u_{-k(m)}(\mathbf{x}^*) \right\}_{m=1}^M\right) \right],
\end{align}
where $\widehat{q}^-_\alpha$ denotes the $\lfloor \alpha (M+1) \rfloor$-th smallest of the values in braces.
The CV+ interval aggregates the predictions of all fold-out models and guarantees
\begin{equation}
	\label{eq:cvplus-guarantee}
	\mathbb{P}\left\{y^* \in \widehat{C}_{1-\alpha}\left(\mathbf{x}^*\right)\right\} \geq 1 - 2\alpha - \sqrt{2/M},
\end{equation}
The J+ variant, obtained for $K = M$, improves the bound to $1 - 2\alpha$, however, these bounds are pessimistic and the empirical coverage of both CV+ and J+ is typically close to $1-\alpha$ for stable models~\cite{barber2021predictive}.
The guarantees hold provided that each fold-out model $\widehat{\mu}_{-k}$ and scale function $u_{-k}$ is trained on $\mathcal{D}_{-k}$ only, and that their hyperparameters are either estimated on $\mathcal{D}_{-k}$ only or fixed independently of the training data, e.g., estimated on a separate dataset.
In contrast, hyperparameters or scale functions estimated on the full dataset $\mathcal{D}_{\text{train}}$ leak the held-out data into the fold-out models and void the guarantees.

\subsection{Nonconformity score normalization}
\label{sec:score-normalization}
For $u_{-k} \equiv 1$, the width of the \gls{cp} interval \eqref{eq:cvplus-interval} varies with $\mathbf{x}^*$ only through the spread of the fold-out predictions, which is typically small compared to the residuals.
The interval then has nearly constant width across the input space, therefore, it can be too wide where the surrogate model is sufficiently accurate or too narrow where it is not accurate enough.
This is a significant limitation, since surrogate error typically varies strongly over the input space. 
This limitation is addressed with \emph{locally adaptive} intervals, which are obtained by choosing the scale function as an estimate of the local magnitude of the prediction error~\cite{kato2023review, lei2018distribution, papadopoulos2008normalized}.
The two main options for the scale function are discussed next.

\subsubsection{Predictive standard deviation}
\label{sec:sigma-normalization}
For models that provide a predictive standard deviation $\widehat{\sigma}$, such as \glspl{gp} (see Section~\ref{sec:gpr}) or other Bayesian models, a natural choice is $u_{-k} = \widehat{\sigma}_{-k}$~\cite{papadopoulos2024guaranteed, jaber2025conformal}. 
The nonconformity scores~\eqref{eq:cv-scores} are then studentized \gls{cv} residuals.
However, $\widehat{\sigma}$ quantifies the uncertainty under the model's own assumptions and depends on the model's training.
It may therefore misrepresent effects that these assumptions do not account for, e.g., heteroscedastic noise or locally varying model error, especially for poorly trained or otherwise misspecified models.

\subsubsection{Learned scale function}
\label{sec:eta-normalization}
Alternatively, the scale function can be learned from the residuals of the regression model~\cite{lei2018distribution, papadopoulos2011reliable}, here as
\begin{equation}
	\label{eq:eta}
	u_{-k}(\mathbf{x}) = \widehat{\eta}_{-k}(\mathbf{x}) = \exp\left( \widehat{\gamma}_{-k}(\mathbf{x}) \right),
\end{equation}
where $\widehat{\gamma}_{-k}$ is an auxiliary regression model trained on log-transformed absolute \gls{cv} residuals.
To retain the guarantees, $\widehat{\eta}_{-k}$ must be trained on $\mathcal{D}_{-k}$ only. 
Moreover, its training residuals should be out-of-sample, since in-sample residuals underestimate the prediction error.
We therefore employ \emph{nested} \gls{cv} residuals~\cite{varma2006bias, bates2024cross}. 
For $\left(\mathbf{x}^{(j)}, y^{(j)}\right) \in \mathcal{D}_l$, $l \neq k$, the nested \gls{cv} residual is obtained as
\begin{equation}
	\label{eq:nested-cv-residual}
	r_j^{\text{CV}, -k} = y^{(j)} - \widehat{\mu}_{-(k,l)}\left(\mathbf{x}^{(j)}\right),
\end{equation}
where $\widehat{\mu}_{-(k,l)}$ is trained on $\mathcal{D}_{\text{train}} \setminus (\mathcal{D}_k \cup \mathcal{D}_l)$, and $\widehat{\gamma}_{-k}$ is trained on the log-residuals $\ln \left| r_j^{\text{CV}, -k} \right|$ for all data points in $\mathcal{D}_{-k}$.
Since log-residuals are noisy targets, the auxiliary model requires a sufficiently large training dataset, possibly regularization as well.
Moreover, computing the nested \gls{cv} residuals requires $\mathcal{O}(K^2)$ pairwise fold-out models in addition to the $K$ fold-out and $K$ auxiliary models. 
For J+, the computational cost becomes prohibitive for most regression models.
However, \gls{gp} models admit closed-form expressions which can be used to mitigate the cost, see Section~\ref{sec:closed-form}.

\section{Gaussian process regression}
\label{sec:gpr}
In \gls{gp} regression~\cite{rasmussen2005gaussian, santner2018design}, the outputs are modeled as observations of the random field
\begin{equation}
	\label{eq:gp_model}
	Y(\mathbf{x}) = \beta + Z(\mathbf{x}) + \varepsilon(\mathbf{x}),
\end{equation}
where $\beta \in \mathbb{R}$ is an unknown constant trend, $Z$ is a zero-mean \gls{gp} with covariance function $\operatorname{Cov}[Z(\mathbf{x}), Z(\mathbf{x}')] = \tau^2 c_{\boldsymbol{\ell}}(\mathbf{x}, \mathbf{x}')$, and $\varepsilon$ is a zero-mean Gaussian noise term with variance $\tau^2 g$, independent of $Z$ and across inputs.
Here, $\tau^2 > 0$ is the process variance and $g \geq 0$ the noise-to-process variance ratio, also called the nugget.
For deterministic simulators, such as \gls{fea} models, the nugget accounts for numerical noise (e.g., due to meshing) and for model misfit. 
Additionally, it acts as a regularization term~\cite{santner2018design}.
The correlation function is of the anisotropic stationary form
\begin{equation}
	\label{eq:kernel}
	c_{\boldsymbol{\ell}}(\mathbf{x}, \mathbf{x}') = k(h),
	\quad
	h = \left( \sum_{j=1}^d \frac{(x_j - x'_j)^2}{\ell_j^2} \right)^{1/2},
\end{equation}
with one length scale $\ell_j$ per input, such that the relevance of each input is learned from the data~\cite{rasmussen2005gaussian}.
Common choices for the kernel $k$ are the Mat\'ern kernels with smoothness parameter $\nu \in \{1/2, 3/2, 5/2\}$, and the squared exponential kernel obtained for $\nu \to \infty$~\cite{rasmussen2005gaussian}:
\begin{subequations}
	\label{eq:matern}
	\begin{align}
		k_{1/2}(h) &= e^{-h}, \\ 
		k_{3/2}(h) &= \left(1 + \sqrt{3}\, h\right) e^{-\sqrt{3}\, h}, \\
		k_{5/2}(h) &= \left(1 + \sqrt{5}\, h + \tfrac{5}{3} h^2\right) e^{-\sqrt{5}\, h}, \\ 
		k_{\infty}(h) &= e^{-h^2/2}.
	\end{align}
\end{subequations}
The methods in this work apply to any valid kernel. 
The kernel choice affects only the efficiency of the prediction intervals, not their coverage guarantees.

Given the training dataset $\mathcal{D}_{\text{train}}$ of Section~\ref{sec:cross-cp}, the covariance matrix of the observations $\mathbf{y} = \left(y^{(1)}, \dots, y^{(M)}\right)^\top$ is $\operatorname{Cov}[\mathbf{y}] = \tau^2 \mathbf{R}$, where $\mathbf{R} = \mathbf{C} + g \mathbf{I}_M$, $C_{ij} = c_{\boldsymbol{\ell}}\left(\mathbf{x}^{(i)}, \mathbf{x}^{(j)}\right)$, and $\mathbf{I}_M$ is the $M \times M$ identity matrix.
For given hyperparameters $\boldsymbol{\theta} = (\boldsymbol{\ell}, g)$, the trend and the process variance admit the closed-form estimates
\begin{equation}
	\label{eq:beta_tau}
	\widehat{\beta} = \frac{\mathbf{1}^\top \mathbf{R}^{-1} \mathbf{y}}{\mathbf{1}^\top \mathbf{R}^{-1} \mathbf{1}},
	\quad
	\widehat{\tau}^2 = \frac{1}{M} \left(\mathbf{y} - \widehat{\beta} \mathbf{1}\right)^\top \mathbf{R}^{-1} \left(\mathbf{y} - \widehat{\beta} \mathbf{1}\right),
\end{equation}
where $\mathbf{1}$ is the $M$-dimensional vector of ones.
The predictive distribution of a new observation $Y(\mathbf{x})$ is Gaussian with mean and variance
\begin{subequations}
	\label{eq:gp_pred}
	\begin{align}
		\widehat{\mu}(\mathbf{x}) &= \widehat{\beta} + \mathbf{c}(\mathbf{x})^\top \mathbf{R}^{-1} \left(\mathbf{y} - \widehat{\beta} \mathbf{1}\right),
		\label{eq:gp_mean} \\
		\widehat{\sigma}^2(\mathbf{x}) &= \widehat{\tau}^2 \left[ 1 + g - \mathbf{c}(\mathbf{x})^\top \mathbf{R}^{-1} \mathbf{c}(\mathbf{x}) + \frac{\left(1 - \mathbf{1}^\top \mathbf{R}^{-1} \mathbf{c}(\mathbf{x})\right)^2}{\mathbf{1}^\top \mathbf{R}^{-1} \mathbf{1}} \right],
		\label{eq:gp_var}
	\end{align}
\end{subequations}
where $\mathbf{c}(\mathbf{x}) = \left(c_{\boldsymbol{\ell}}\left(\mathbf{x}, \mathbf{x}^{(1)}\right), \dots, c_{\boldsymbol{\ell}}\left(\mathbf{x}, \mathbf{x}^{(M)}\right)\right)^\top$~\cite{santner2018design}.
The predictive variance includes the noise variance and accounts for the estimation of the trend.
The predictive mean is linear in the outputs, i.e., $\widehat{\mu}(\mathbf{x}) = \boldsymbol{\lambda}(\mathbf{x})^\top \mathbf{y}$ with weights $\boldsymbol{\lambda}(\mathbf{x}) \in \mathbb{R}^M$.

The hyperparameters $\boldsymbol{\theta} = (\boldsymbol{\ell}, g)$ are estimated by maximum likelihood, i.e., by minimizing the negative log-likelihood function
\begin{equation}
	\label{eq:profile_nll}
	\mathcal{L}(\boldsymbol{\theta}) = \frac{M}{2} \ln \widehat{\tau}^2(\boldsymbol{\theta}) + \frac{1}{2} \ln \det \mathbf{R}(\boldsymbol{\theta}),
\end{equation}
with $\widehat{\beta}$ and $\widehat{\tau}^2$ inserted from \eqref{eq:beta_tau}.
The minimization commonly employs a gradient-based optimizer with multiple starting points, which are fixed independently of the data.
The fitted \gls{gp} is then a deterministic function of the training data that is invariant to its ordering, i.e., a symmetric training algorithm as required in Section~\ref{sec:cross-cp}.
If several kernels are considered, the kernel itself can be treated as an additional, discrete hyperparameter.

Given the predictive distribution \eqref{eq:gp_pred}, the standard \gls{gp} \emph{credible interval} at significance level $\alpha$ is
\begin{equation}
	\label{eq:gp_credible}
	\widehat{C}_{1-\alpha}(\mathbf{x}^*) = \left[ \widehat{\mu}(\mathbf{x}^*) \pm \Phi^{-1}(1 - \alpha/2)\, \widehat{\sigma}(\mathbf{x}^*) \right],
\end{equation}
where $\Phi^{-1}$ denotes the quantile function of the standard normal distribution.
This interval attains the coverage $1-\alpha$ if the true outputs are a realization of \eqref{eq:gp_model} and the hyperparameters and process variance are known.
In practice, however, the model is misspecified at least to some degree, while the hyperparameters are estimated.
Hence, the \gls{gp} credible interval has no coverage guarantee.

\section{Locally adaptive cross-conformal Gaussian process regression}
\label{sec:la-cp-gpr}

\subsection{Scale functions for locally adaptive prediction intervals}
\label{sec:la-intervals}
We consider the two scale functions of Section~\ref{sec:score-normalization}. 
With either scale function, the nonconformity scores \eqref{eq:cv-scores} and the CV+ interval \eqref{eq:cvplus-interval} are evaluated with the \gls{gp} fold-out models. 
As before, the J+ interval follows for $K = M$.

\subsubsection{Predictive standard deviation}
\label{sec:gp-sigma}
The scale function is the predictive standard deviation \eqref{eq:gp_var} of the fold-out \gls{gp}.
For fixed hyperparameters, \eqref{eq:gp_var} depends on the observed outputs only through the factor $\widehat{\tau}^2$, which is common to all inputs, while its variation over the input space is determined by the training inputs alone.
Normalization by $\widehat{\sigma}_{-k}$ therefore accounts for the local density of the training data, but not for heteroscedastic noise or locally varying model error.

\subsubsection{Learned scale function} 
\label{sec:gp-eta}
The auxiliary model $\widehat{\gamma}_{-k}$ in \eqref{eq:eta} is a \gls{gp} with the structure described in Section~\ref{sec:gpr}, trained on the log-transformed nested \gls{cv} residuals \eqref{eq:nested-cv-residual} of the data points in $\mathcal{D}_{-k}$.
The log-transformed targets need additional stabilization.
First, the absolute nested residuals $\left| r_j^{\text{CV},-k} \right|$ are floored at $10^{-3}$ times their median over $\mathcal{D}_{-k}$, to avoid excessively large negative log-residuals.
Second, to limit extreme values and reduce the influence of outliers, the log-residuals are winsorized at their empirical $5\%$ and $99\%$ quantiles $z_{\text{lo}}^{(-k)}$ and $z_{\text{hi}}^{(-k)}$, which yields the stabilized targets $z_j^{(-k)}$.
The scale function is similarly clipped, such that
\begin{equation}
	\label{eq:eta_clipped}
	\widehat{\eta}_{-k}(\mathbf{x}) = \min\left\{ \max\left\{ e^{\widehat{\gamma}_{-k}(\mathbf{x})}, e^{z_{\text{lo}}^{(-k)}} \right\}, e^{z_{\text{hi}}^{(-k)}} \right\}.
\end{equation}
All stabilization steps use the residuals of $\mathcal{D}_{-k}$ only, such that $\widehat{\eta}_{-k}$ remains a function solely of $\mathcal{D}_{-k}$ and the coverage guarantees remain valid.

\subsection{Fold-out quantities in closed form}
\label{sec:closed-form}
For fixed hyperparameters, the predictions of a \gls{gp} trained on a subset of the training data are available in closed form, without refitting~\cite{dubrule1983cross, ginsbourger2025fast}.
Let $I, J \subset \{1, \dots, M\}$ be index sets, with $\mathbf{v}_I$ denoting the sub-vector of a vector $\mathbf{v} \in \mathbb{R}^M$ with entries in $I$, and $\mathbf{A}_{IJ}$ denoting the sub-matrix of a matrix $\mathbf{A} \in \mathbb{R}^{M \times M}$ with rows in $I$ and columns in $J$.
Further, let $\widehat{\mu}_{-I}$ and $\widehat{\sigma}_{-I}$ denote the predictive mean and standard deviation of the \gls{gp} trained on the data with indices not in $I$, with the same hyperparameters $\boldsymbol{\theta}$ and process variance $\widehat{\tau}^2$, and with the trend $\widehat{\beta}$ re-estimated on the reduced data.
We define:
\begin{subequations}
	\label{eq:Q}
	\begin{align}
		\mathbf{Q} &= \mathbf{R}^{-1} - \frac{\mathbf{R}^{-1} \mathbf{1} \mathbf{1}^\top \mathbf{R}^{-1}}{\mathbf{1}^\top \mathbf{R}^{-1} \mathbf{1}}, \\
		\widetilde{\mathbf{a}} &= \mathbf{Q} \mathbf{y}, \\
		\boldsymbol{\lambda}(\mathbf{x}) &= \mathbf{Q}\, \mathbf{c}(\mathbf{x}) + \frac{\mathbf{R}^{-1} \mathbf{1}}{\mathbf{1}^\top \mathbf{R}^{-1} \mathbf{1}},
	\end{align}
\end{subequations}
where $\boldsymbol{\lambda}(\mathbf{x})$ are the weights of the predictive mean \eqref{eq:gp_mean}, such that $\widehat{\mu}(\mathbf{x}) = \boldsymbol{\lambda}(\mathbf{x})^\top \mathbf{y}$. 
The \gls{cv} residuals at the held-out data points and the predictions at an arbitrary input $\mathbf{x}$ are then given by
\begin{subequations}
	\label{eq:fold_formulas}
	\begin{align}
		\mathbf{r}_I^{\text{CV}} &= \mathbf{y}_I - \widehat{\mu}_{-I}\left(\mathbf{X}_I\right) = \mathbf{Q}_{II}^{-1}\, \widetilde{\mathbf{a}}_I,
		\label{eq:fold_resid} \\
		\widehat{\mu}_{-I}(\mathbf{x}) &= \widehat{\mu}(\mathbf{x}) - \boldsymbol{\lambda}_I(\mathbf{x})^\top \mathbf{r}_I^{\text{CV}},
		\label{eq:fold_mean} \\
		\widehat{\sigma}_{-I}^2(\mathbf{x}) &= \widehat{\sigma}^2(\mathbf{x}) + \widehat{\tau}^2\, \boldsymbol{\lambda}_I(\mathbf{x})^\top \mathbf{Q}_{II}^{-1}\, \boldsymbol{\lambda}_I(\mathbf{x}),
		\label{eq:fold_var}
	\end{align}
\end{subequations}
where $\mathbf{X}_I$ are the rows of $\mathbf{X} = [\mathbf{x}^{(1)}, \dots, \mathbf{x}^{(M)}]^\top$ with indices in $I$.
The predictive variances at the held-out inputs are $\widehat{\sigma}_{-I}^2\left(\mathbf{x}^{(i)}\right) = \widehat{\tau}^2 \left[\mathbf{Q}_{II}^{-1}\right]_{ii}$.
Since $\widehat{\tau}^2$ is common to all fold-out models, it cancels between the normalized scores \eqref{eq:cv-scores} and the interval \eqref{eq:cvplus-interval}, such that its dependence on the held-out outputs does not affect the coverage guarantees.
The equivalent expressions for J+ are obtained for $K=M$ and $I =\left\{i\right\}$.
Note that these expressions hold for any kernel.

\subsubsection{Fold-out models and nested residuals}
Let $I_k$ denote the index set of fold $\mathcal{D}_k$.
Setting $I = I_k$ in \eqref{eq:fold_formulas} yields the \gls{cv} residuals in \eqref{eq:cv-scores}, the fold-out model $\widehat{\mu}_{-k}$, and its predictive standard deviation $\widehat{\sigma}_{-k}$.
The nested \gls{cv} residuals \eqref{eq:nested-cv-residual} follow from \eqref{eq:fold_resid} with $I = I_k \cup I_l$, such that
\begin{equation}
	\label{eq:nested_resid_closed}
	\begin{bmatrix}
		\mathbf{r}^{\text{CV},-l}_{I_k} \\[2pt]
		\mathbf{r}^{\text{CV},-k}_{I_l}
	\end{bmatrix}
	=
	\begin{bmatrix}
		\mathbf{Q}_{I_k I_k} & \mathbf{Q}_{I_k I_l} \\[2pt]
		\mathbf{Q}_{I_l I_k} & \mathbf{Q}_{I_l I_l}
	\end{bmatrix}^{-1}
	\begin{bmatrix}
		\widetilde{\mathbf{a}}_{I_k} \\[2pt]
		\widetilde{\mathbf{a}}_{I_l}
	\end{bmatrix},
\end{equation}
where $\mathbf{r}^{\text{CV},-k}_{I_l}$ collects the residuals $r_j^{\text{CV},-k}$, $j \in I_l$, used for $\widehat{\gamma}_{-k}$, and $\mathbf{r}^{\text{CV},-l}_{I_k}$ collects the residuals $r_j^{\text{CV},-l}$, $j \in I_k$, used for $\widehat{\gamma}_{-l}$.

\subsubsection{Auxiliary models}
The same expressions apply to the auxiliary \glspl{gp} $\widehat{\gamma}_{-k}$ of Section~\ref{sec:gp-eta}.
Let $\mathbf{R}_\gamma$, $\mathbf{Q}_\gamma$, and $\boldsymbol{\lambda}_\gamma(\mathbf{x})$ denote the corresponding quantities introduced in Section~\ref{sec:gpr} and \eqref{eq:Q} for the auxiliary \gls{gp}. 
Also let $\mathbf{z}^{(-k)} \in \mathbb{R}^M$ collect the stabilized targets $z_j^{(-k)}$ of $\widehat{\gamma}_{-k}$ for $j \notin I_k$, with zero values for $j \in I_k$.
Then, \eqref{eq:fold_resid} and \eqref{eq:fold_mean} yield
\begin{equation}
	\label{eq:aux_fold_mean}
	\widehat{\gamma}_{-k}(\mathbf{x}) = \boldsymbol{\lambda}_\gamma(\mathbf{x})^\top \mathbf{z}^{(-k)} - \boldsymbol{\lambda}_{\gamma, I_k}(\mathbf{x})^\top \left[\mathbf{Q}_\gamma\right]_{I_k I_k}^{-1} \left[\mathbf{Q}_\gamma \mathbf{z}^{(-k)}\right]_{I_k},
\end{equation}
which does not depend on the zero entries of $\mathbf{z}^{(-k)}$, since the auxiliary \gls{gp} trained on $\mathcal{D}_{-k}$ does not see them.

\subsection{Hyperparameter estimation and coverage guarantees}
\label{sec:hyperparameters}
As noted in Section~\ref{sec:cv-cp}, the CV+ (and J+) coverage guarantee requires that the hyperparameters of each fold-out model $\widehat{\mu}_{-k}$ and of each auxiliary model $\widehat{\gamma}_{-k}$ are either estimated on $\mathcal{D}_{-k}$ only or fixed independently of the training data.
We therefore consider three settings:
\begin{description}
	\item[Independently estimated hyperparameters:] The hyperparameters of the base and auxiliary \glspl{gp} are estimated on an independent dataset, disjoint from the training and test data, commonly called the \emph{pilot} dataset.
	For the auxiliary \gls{gp}, the targets are the stabilized log-transformed \gls{cv} residuals of this dataset.
	All fold-out quantities are available in closed form (see Section~\ref{sec:closed-form}) and the coverage guarantee holds, at the price of reserving part of the available data solely for hyperparameter estimation.
	\item[Refitted hyperparameters:] The hyperparameters of each fold-out model $\widehat{\mu}_{-k}$ are estimated on $\mathcal{D}_{-k}$, and those of each auxiliary model $\widehat{\gamma}_{-k}$ on its stabilized targets.
	The nested residuals of $\mathcal{D}_{-k}$ are computed by \eqref{eq:fold_resid} with the correlation matrix and hyperparameters of $\widehat{\mu}_{-k}$, such that $\widehat{\gamma}_{-k}$ depends on $\mathcal{D}_{-k}$ only.
	The coverage guarantee then holds without additional data, at the price of one hyperparameter estimation per fold-out model, see Section~\ref{sec:cost}.
	\item[Full-data hyperparameters:] The hyperparameters are estimated once on the full dataset $\mathcal{D}_{\text{train}}$ and then used for all fold-out models.
	All fold-out quantities are then available in closed form (see Section~\ref{sec:closed-form}).
	This approach leaks the held-out data into the fold-out models through the hyperparameters, hence, no finite-sample guarantee holds.
	However, it is common practice.
\end{description}

Table~\ref{tab:guarantees} summarizes the coverage guarantees of the considered cross-\gls{cp} methods for \gls{gp} regression in these three settings, where the \gls{cp} variants are denoted by method and scale function.
For completeness, the table also includes the \gls{gp} credible interval \eqref{eq:gp_credible} and the full \gls{cp} method for \gls{gp} regression proposed by Papadopoulos~\cite{papadopoulos2024guaranteed}, with studentized \gls{loo} residuals as nonconformity scores, denoted by full \gls{cp}/$\widehat{\sigma}$.
Full \gls{cp} is not a cross-\gls{cp} method. 
Instead, it considers every candidate value $y$ for the unknown output $y^*$, computes the nonconformity scores of all $M+1$ data points of the augmented dataset $\mathcal{D}_{\text{train}} \cup \{(\mathbf{x}^*, y)\}$, and includes $y$ in the prediction set if the score of the test point is not among the $\lfloor \alpha (M+1) \rfloor$ largest ones. 
It is included due to the fact that, for independently estimated hyperparameters, the J+/$\widehat{\sigma}$ interval coincides with the full \gls{cp}/$\widehat{\sigma}$ set, see Proposition~\ref{prop:jplus-fullcp} and its proof in Appendix~\ref{app:equivalence}.
Therefore, in the independent setting, the coverage guarantee of J+/$\widehat{\sigma}$ is the nominal $1-\alpha$, which is an improvement over the general $1-2\alpha$ guarantee of J+~\cite{barber2021predictive}. 
To the best of our knowledge, this is a new result. 
It should be noted that Pion and Vazquez~\cite[Proposition 4.6]{pion2025design} present algebraic results close to the equivalence, however, without stating it.

\begin{table}[pos=t!]
	\caption{Coverage guarantees of the considered variants of \gls{cp} for \gls{gp} regression for the three hyperparameter estimation settings.}
	\label{tab:guarantees}
	\begin{tabular}{@{}llll@{}}
		\toprule
		Variant & Independent & Refitted & Full data \\
		\midrule
		CV+/$1$ & $1 - 2\alpha - \sqrt{2/M}$ & $1 - 2\alpha - \sqrt{2/M}$ & none \\
		CV+/$\widehat{\sigma}$ & $1 - 2\alpha - \sqrt{2/M}$ & $1 - 2\alpha - \sqrt{2/M}$ & none \\
		CV+/$\widehat{\eta}$ & $1 - 2\alpha - \sqrt{2/M}$ & $1 - 2\alpha - \sqrt{2/M}$ & none \\
		J+/$1$ & $1 - 2\alpha$ & $1 - 2\alpha$ & none \\
		J+/$\widehat{\sigma}$~\cite{jaber2025conformal} & $1 - \alpha^{\ast}$ & $1 - 2\alpha$\textsuperscript{$\dagger$} & none \\
		J+/$\widehat{\eta}$ & $1 - 2\alpha$ & $1 - 2\alpha$\textsuperscript{$\dagger$} & none \\
		Full \gls{cp}/$\widehat{\sigma}$~\cite{papadopoulos2024guaranteed} & $1 - \alpha$ & $1-\alpha$\textsuperscript{$\ddagger$} & none \\
		\gls{gp} credible interval & none & none & none \\
		\bottomrule
	\end{tabular}
	
	\vspace{2pt}
	{\footnotesize \textsuperscript{$\ast$}Coincides with full \gls{cp}/$\widehat{\sigma}$, see Proposition~\ref{prop:jplus-fullcp} and its proof in Appendix~\ref{app:equivalence}.}
	
	{\footnotesize \textsuperscript{$\dagger$}Becomes intractable for increasing training dataset size.}
	
	{\footnotesize \textsuperscript{$\ddagger$}Intractable as it requires hyperparameters estimated on the augmented dataset for every candidate output value.} 
\end{table}

\subsection{Algorithm and computational cost}
\label{sec:cost}
The complete procedure is summarized in Algorithm~\ref{alg:la-cvplus} for all three hyperparameter estimation settings of Section~\ref{sec:hyperparameters}.

\subsubsection{Independent or full-data hyperparameters}
\label{sec:cost-no-refit}
All fold-out quantities follow from the closed-form expressions of Section~\ref{sec:closed-form}, and no model needs to be refitted.
The cost is then dominated by the Cholesky factorizations of $\mathbf{R}$ and $\mathbf{R}_\gamma$ at $\mathcal{O}(M^3)$ operations each, and by the evaluation of $\boldsymbol{\lambda}(\mathbf{x}^*)$ and $\boldsymbol{\lambda}_\gamma(\mathbf{x}^*)$ at $\mathcal{O}(M^2)$ operations per test input.
The fold-out quantities \eqref{eq:fold_formulas} require the inversion of the $K$ matrices $\mathbf{Q}_{I_k I_k}$ at $\mathcal{O}(M^3/K^2)$ operations in total. 
Similarly, the inversion of the $K(K-1)/2$ matrices needed for the nested residuals \eqref{eq:nested_resid_closed} adds $\mathcal{O}(M^3/K)$ operations.
The auxiliary models \eqref{eq:aux_fold_mean} add $\mathcal{O}(M^2)$ operations per fold for the product $\mathbf{Q}_\gamma \mathbf{z}^{(-k)}$.
The total algorithmic complexity is $\mathcal{O}(M^3)$, which is of the same order as a single \gls{gp} with fixed hyperparameters, plus the one-time hyperparameter estimation.
In contrast, without the closed-form expressions, $K$ fold-out base models, $K(K-1)/2$ pairwise fold-out base models, and $K$ auxiliary models must be trained separately. 
This results in a complexity $\mathcal{O}(K^2 M^3)$ for CV+ and $\mathcal{O}(M^5)$ for J+.

\subsubsection{Refitted hyperparameters}
\label{sec:cost-refit}
If the hyperparameters are re-estimated within each fold, each fold-out model requires its own maximum likelihood estimation, with repeated factorizations at $\mathcal{O}(M^3)$ operations per optimizer iteration and starting point.
The nested residuals of $\mathcal{D}_{-k}$ then follow from \eqref{eq:fold_resid}, applied with the correlation matrix and hyperparameters of the fold-out model $\widehat{\mu}_{-k}$.
CV+ thus requires $K$ hyperparameter estimations for the base \gls{gp} and, if $u_{-k} = \widehat{\eta}_{-k}$, $K$ hyperparameter estimations for the auxiliary \gls{gp}. 
This remains affordable for moderate $K$.
In contrast, the cost of J+ becomes prohibitive already for a few hundred data points, as it requires $M$ hyperparameter estimations for the base \gls{gp} and, if $u_{-k} = \widehat{\eta}_{-k}$, another $M$ estimations for the auxiliary \gls{gp}.

\begin{algorithm}[t]
	\caption{Locally adaptive CV+ for \gls{gp} regression}
	\label{alg:la-cvplus}
	\begin{algorithmic}[1]
		\Require $\mathcal{D}_{\text{train}}$, fold index sets $I_1, \dots, I_K$, scale function $u \in \{1, \widehat{\sigma}, \widehat{\eta}\}$, hyperparameter estimation setting, significance level $\alpha$, test input $\mathbf{x}^*$
		\If{hyperparameters estimated once}
		\State Estimate the \gls{gp} hyperparameters on the independent dataset or on $\mathcal{D}_{\text{train}}$ by \eqref{eq:profile_nll}
		\State If $u = \widehat{\eta}$: estimate the auxiliary \gls{gp} hyperparameters on the stabilized log-transformed \gls{cv} residuals of the same dataset
		\State Compute $\mathbf{Q}$, $\widetilde{\mathbf{a}}$, and $\boldsymbol{\lambda}(\mathbf{x}^*)$ by \eqref{eq:Q}
		\For{$k = 1, \dots, K$}
		\State Compute $\mathbf{r}^{\text{CV}}_{I_k}$, $\widehat{\mu}_{-k}(\mathbf{x}^*)$, and $\widehat{\sigma}_{-k}$ at $\mathbf{x}^*$ and $\mathbf{X}_{I_k}$ by \eqref{eq:fold_formulas}
		\EndFor
		\If{$u = \widehat{\eta}$}
		\State Compute all nested residuals by \eqref{eq:nested_resid_closed}
		\State Compute $\mathbf{Q}_\gamma$ and $\boldsymbol{\lambda}_\gamma(\mathbf{x}^*)$
		\For{$k = 1, \dots, K$}
		\State Compute the stabilized targets $\mathbf{z}^{(-k)}$ (Section~\ref{sec:gp-eta})
		\State Compute $\widehat{\eta}_{-k}$ at $\mathbf{x}^*$ and $\mathbf{X}_{I_k}$ by \eqref{eq:aux_fold_mean} and \eqref{eq:eta_clipped}
		\EndFor
		\EndIf
		\Else \Comment{refitted hyperparameters}
		\For{$k = 1, \dots, K$}
		\State Estimate the \gls{gp} hyperparameters on $\mathcal{D}_{-k}$ by \eqref{eq:profile_nll}
		\State Compute $\mathbf{r}^{\text{CV}}_{I_k}$, $\widehat{\mu}_{-k}(\mathbf{x}^*)$, and $\widehat{\sigma}_{-k}$ at $\mathbf{x}^*$ and $\mathbf{X}_{I_k}$ by \eqref{eq:gp_pred}
		\If{$u = \widehat{\eta}$}
		\State Compute the nested residuals of $\mathcal{D}_{-k}$ by \eqref{eq:fold_resid} within $\widehat{\mu}_{-k}$
		\State Compute the stabilized targets (Section~\ref{sec:gp-eta})
		\State Estimate the auxiliary \gls{gp} hyperparameters on these targets by \eqref{eq:profile_nll}
		\State Compute $\widehat{\eta}_{-k}$ at $\mathbf{x}^*$ and $\mathbf{X}_{I_k}$ by \eqref{eq:gp_mean} and \eqref{eq:eta_clipped}
		\EndIf
		\EndFor
		\EndIf
		\State Compute the scores $s_m$, $m = 1, \dots, M$, by \eqref{eq:cv-scores}
		\State \Return $\widehat{C}_{1-\alpha}(\mathbf{x}^*)$ by \eqref{eq:cvplus-interval}
	\end{algorithmic}
\end{algorithm}

\section{Application: Data-driven modeling and design of traction electric motors}
\label{sec:galfer}
We apply the locally adaptive cross-conformal \gls{gp} surrogates of Section~\ref{sec:la-cp-gpr} for data-driven electric motor design. 
To that end, we employ the Galileo Ferraris contest dataset~\cite{ferrari2025dataset, solimene2025galileo}, which provides multiphysics simulation results for traction motors.
The dataset comprises three interior permanent magnet synchronous motors, designed for a full electric (Motor~A), a full hybrid (Motor~B), and a mild hybrid (Motor~C) vehicle.
Each motor design is described by the $d = 8$ design variables listed in Table~\ref{tab:galfer} and evaluated with coupled electromagnetic, thermal, and structural \gls{fea} models~\cite{ferrari2025multiphysics}.
Here, the output of interest is the von Mises equivalent stress, denoted by VM and measured in MPa, which is critical for the mechanical integrity of the motor. 
It is also subject to the design limit $\text{VM} \leq 455\,\text{MPa}$~\cite{solimene2025galileo}, thus allowing us to evaluate the different cross-conformal \gls{gp} surrogates for the practical and engineering-relevant task of design screening.

\begin{table}[pos=t!]
	\caption{Galileo Ferraris contest motors: design variables~\cite{solimene2025galileo, ferrari2025multiphysics} and share of designs satisfying the von Mises stress limit~\cite{ferrari2025dataset}.}
	\label{tab:galfer}
	\centering
	\setlength{\tabcolsep}{3.5pt}
	\begin{tabular}{@{}llccc@{}}
		\toprule
		& & Motor~A & Motor~B & Motor~C \\
		\midrule
		$d_\alpha$ & barrier position [p.u.] & $[0.65, 0.85]$ & $[0.40, 0.85]$ & $[0.50, 0.60]$ \\
		$h_\text{c}$ & barrier width [p.u.] & $[0.3, 0.7]$ & $[0.3, 0.7]$ & $[0.30, 0.45]^{\ast}$ \\
		$r$ & rotor radius [mm] & $[60, 78]$ & $[72, 90]$ & $[78, 109]$ \\
		$w_\text{t}$ & tooth width [mm] & $[3.8, 6.3]$ & $[5.0, 9.0]$ & $[3.4, 10.0]$ \\
		$l_\text{t}$ & tooth length [mm] & $[15.0, 22.5]$ & $[12, 36]^{\ast}$ & $[15.2, 32.0]$ \\
		$w_\text{o}$ & slot opening [p.u.] & $[0.1, 0.4]$ & $[0.1, 0.4]$ & $[0.1, 0.4]$ \\
		$dxIB$ & barrier shift [mm] & $[-4, 6]$ & $[-4, 8]$ & $[-3, 6]$ \\
		$\gamma$ & current phase angle [$^\circ$] & $[30, 60]$ & $[35, 75]$ & $[35, 75]$ \\
		\midrule
		\multicolumn{2}{@{}l}{$\text{VM} \leq 455\,\text{MPa}$} & $84.8\,\%$ & $69.6\,\%$ & $99.8\,\%$ \\
		\bottomrule
	\end{tabular}
	
	\vspace{2pt}
	{\footnotesize \textsuperscript{$\ast$}Range of the published data, which differs from the dataset documentation.}
\end{table}

\subsection{Experimental setup}
\label{sec:galfer-setup}
We draw $N_{\text{test}} = 1000$ test designs and $M_{\max} = 500$ training designs randomly and uniformly without replacement from the original dataset of each motor, so that the training and test data are exchangeable.
We consider three significance levels ($\alpha \in \left\{0.1, 0.05, 0.01\right\}$), three training dataset sizes ($M \in \left\{150, 300, 500\right\}$, i.e., the first $M$ of the $M_{\max}$ training designs), and the three hyperparameter estimation settings from Section~\ref{sec:hyperparameters}.
In the \emph{independent} setting, the hyperparameters are estimated on the first $\lfloor M/3 \rfloor$ of the $M$ training designs, which serve as pilot data and are then discarded, such that the remaining $M - \lfloor M/3 \rfloor$ designs are used for training and calibration.
In the \emph{refitted} setting, the hyperparameters are re-estimated within each fold.
In the \emph{full-data} setting, the hyperparameters are estimated once on the $M$ training designs.
All three settings thus use the same budget of $M$ designs, while the independent setting trains and calibrates the surrogate on fewer designs, e.g., $200$ instead of $300$ for $M = 300$.
Recall from Section~\ref{sec:hyperparameters} that the full-data setting forgoes the coverage guarantee.

The base and auxiliary \glspl{gp} employ the anisotropic Mat\'ern-5/2 kernel with a constant trend.
The design variables are scaled to $[0, 1]$ by their ranges.
The hyperparameters are estimated with L-BFGS-B from five data-independent starting points, with $\ell_j \in [0.05, 20]$ and $g \in [10^{-6}, 10]$ for the base \gls{gp} and $g \in [0.1, 100]$ for the auxiliary \gls{gp}.
The \gls{cp} variants are denoted by method and scale function as in Table~\ref{tab:guarantees}.
The CV+ variants use $K = 10$ folds throughout.

In the following, we examine, first, the accuracy of the \gls{gp} models and the computational cost induced by the different cross-\gls{cp} variants (Section~\ref{sec:galfer-accuracy-cost}).
Second, we assess the coverage provided by the different cross-\gls{cp} variants and the efficiency of their intervals (Section~\ref{sec:galfer-coverage}).
Third, the cross-conformal \gls{gp} surrogates are employed for design screening (Section~\ref{sec:galfer-screening}).
In all cases, the cross-conformal intervals are additionally compared against the \gls{gp} credible intervals.
Moreover, the computational cost comparisons also include the full \gls{cp}/$\widehat{\sigma}$ variant~\cite{papadopoulos2024guaranteed}.
All numerical experiments are repeated $50$ times, with the exception of the timing measurements ($5$ repetitions).

A numerical validation of Proposition~\ref{prop:jplus-fullcp} is also performed, with hyperparameters estimated on $200$ independent reference designs, where J+/$\widehat{\sigma}$ coincides with full \gls{cp}/$\widehat{\sigma}$ in all cases. 
The corresponding results are presented in Appendix~\ref{app:equivalence}.

\subsection{Surrogate model accuracy and computational cost of conformal prediction}
\label{sec:galfer-accuracy-cost}
The surrogate's accuracy is quantified on the test designs by the \gls{rmse} and the coefficient of determination $R^2$, respectively given as
\begin{subequations}
	\label{eq:rmse-r2}
	\begin{align}
		\text{RMSE} &= \sqrt{\frac{1}{N_{\text{test}}} \sum_{i=1}^{N_{\text{test}}} \left( y^*_i - \widehat{\mu}\left(\mathbf{x}^*_i\right) \right)^2}, \label{eq:rmse}
		\\
		R^2 &= 1 - \frac{N_{\text{test}}\, \text{RMSE}^2}{\sum_{i=1}^{N_{\text{test}}} \left( y^*_i - \bar{y}^* \right)^2}, \label{eq:r2}
	\end{align}
\end{subequations}
where $\bar{y}^* = \frac{1}{N_{\text{test}}} \sum_{i=1}^{N_{\text{test}}} y^*_i$ and $\widehat{\mu}$ is the \gls{gp} predictive mean \eqref{eq:gp_mean}.
The \gls{rmse} is expressed in the physical unit of the output and is thus directly comparable to the design limit.
The $R^2$ is scale-free and normalizes the error by the variability of the output, which differs considerably between the motors, therefore allowing comparisons across motors.

\begin{table}[pos=t!]
	\caption{Test \gls{rmse} and $R^2$ of the \gls{gp} surrogates for the von Mises stress (mean $\pm$ standard deviation over $50$ repetitions). The refitted and full-data settings share the same training dataset and point predictions.}
	\label{tab:r2}
	\centering
	\begin{tabular}{@{}llcccccc@{}}
		\toprule
		& & \multicolumn{2}{c}{$M = 150$} & \multicolumn{2}{c}{$M = 300$} & \multicolumn{2}{c}{$M = 500$} \\
		\cmidrule(lr){3-4} \cmidrule(lr){5-6} \cmidrule(l){7-8}
		Motor & Metric & Independent & Refitted/Full & Independent & Refitted/Full & Independent & Refitted/Full \\
		\midrule
		\multirow{2}{*}{A} & RMSE [MPa] & $19.8 \pm 2.4$ & $16.9 \pm 1.0$ & $16.5 \pm 1.3$ & $15.5 \pm 0.8$ & $15.4 \pm 0.7$ & $14.9 \pm 0.5$ \\
		& $R^2$ & $0.912 \pm 0.021$ & $0.937 \pm 0.008$ & $0.939 \pm 0.010$ & $0.947 \pm 0.005$ & $0.947 \pm 0.005$ & $0.951 \pm 0.003$ \\
		\midrule
		\multirow{2}{*}{B} & RMSE [MPa] & $38.9 \pm 6.2$ & $31.6 \pm 2.7$ & $31.2 \pm 3.3$ & $26.5 \pm 1.6$ & $27.3 \pm 1.7$ & $24.2 \pm 1.3$ \\
		& $R^2$ & $0.960 \pm 0.014$ & $0.974 \pm 0.005$ & $0.975 \pm 0.006$ & $0.982 \pm 0.002$ & $0.981 \pm 0.003$ & $0.985 \pm 0.002$ \\
		\midrule
		\multirow{2}{*}{C} & RMSE [MPa] & $15.4 \pm 2.1$ & $13.4 \pm 1.2$ & $12.5 \pm 0.9$ & $11.3 \pm 0.7$ & $11.4 \pm 0.7$ & $10.4 \pm 0.5$ \\
		& $R^2$ & $0.931 \pm 0.021$ & $0.948 \pm 0.010$ & $0.954 \pm 0.007$ & $0.963 \pm 0.004$ & $0.962 \pm 0.004$ & $0.969 \pm 0.003$ \\
		\bottomrule
	\end{tabular}
\end{table}

Table~\ref{tab:r2} lists the test \gls{rmse} and $R^2$ values of the \gls{gp} surrogates.
All \gls{cp} variants and the \gls{gp} credible interval share the same point prediction, i.e., the predictive mean of the \gls{gp} trained on the available data, and differ only in the interval constructed around it.
Both metrics therefore depend only on the hyperparameter estimation setting, the motor, and the training dataset size, but not on the \gls{cp} method or the significance level.
In the independent setting, the \gls{gp} surrogate is trained on only $M - \lfloor M/3 \rfloor$ designs, with hyperparameters estimated on $\lfloor M/3 \rfloor$ designs.
Its accuracy is therefore lower and more variable.
In the refitted setting, while the CV+ intervals are constructed from the fold-out models only, the point prediction is given by the \gls{gp} model trained on all $M$ designs, including hyperparameters estimation. 
Hence, it coincides with the point prediction of the full-data setting.

Based on the $R^2$ metric, the \gls{gp} surrogates are consistently most accurate for Motor~B and least accurate for Motor~A. 
At the same time, the \gls{rmse} takes its highest values for Motor~B. 
This apparent contradiction can be explained by the variability of the von Mises stress, which differs considerably between the motors.
That is, its standard deviation over the respective dataset is much higher for Motor~B ($197$ MPa), compared to Motor~A ($67$ MPa) and Motor~C ($59$ MPa).
Relative to this variability, the surrogate is most accurate for Motor~B, as indicated by the $R^2$, although its absolute errors are the largest, as indicated by the \gls{rmse}.
In any case, the prediction errors are not negligible compared to the distance of many designs from the limit $\text{VM} \leq 455\,\text{MPa}$, which motivates reliable prediction intervals.

\begin{table}[pos=t!]
	\caption{Computation time (in seconds) of the prediction intervals at all $N_{\text{test}} = 1000$ test designs for the different \gls{cp} variants, hyperparameter estimation settings, and training dataset sizes. 
		The reported times include the hyperparameter estimation of the base \gls{gp} for all variants and additionally of the auxiliary \gls{gp} for the $\widehat{\eta}$ variants. 
		Mean timings over the three motors and $5$ repetitions on a single CPU core.}
	\label{tab:cost}
	\centering
	\small
	\setlength{\tabcolsep}{4pt}
	\begin{tabular}{@{}lccccccccc@{}}
		\toprule
		& \multicolumn{3}{c}{Independent} & \multicolumn{3}{c}{Refitted} & \multicolumn{3}{c}{Full data} \\
		\cmidrule(lr){2-4} \cmidrule(lr){5-7} \cmidrule(l){8-10}
		$M$ & $150$ & $300$ & $500$ & $150$ & $300$ & $500$ & $150$ & $300$ & $500$ \\
		\midrule
		CV+/$1$ & 0.093 & 0.24 & 0.51 & 3.5 & 14 & 51 & 0.47 & 1.8 & 6.2 \\
		CV+/$\widehat{\sigma}$ & 0.093 & 0.24 & 0.51 & 3.5 & 14 & 51 & 0.47 & 1.8 & 6.2 \\
		CV+/$\widehat{\eta}$ & 0.21 & 0.63 & 1.3 & 9.9 & 35 & 119 & 1.2 & 4.6 & 16 \\
		J+/$1$ & 0.095 & 0.25 & 0.53 & 64\textsuperscript{$\dagger$} & 551\textsuperscript{$\dagger$} & 3119\textsuperscript{$\dagger$} & 0.48 & 1.8 & 6.2 \\
		J+/$\widehat{\sigma}$ & 0.096 & 0.25 & 0.53 & 64\textsuperscript{$\dagger$} & 551\textsuperscript{$\dagger$} & 3119\textsuperscript{$\dagger$} & 0.48 & 1.8 & 6.2 \\
		J+/$\widehat{\eta}$ & 0.24 & 0.73 & 1.5 & 171\textsuperscript{$\dagger$} & 1386\textsuperscript{$\dagger$} & 7253\textsuperscript{$\dagger$} & 1.2 & 4.7 & 16 \\
		Full \gls{cp}/$\widehat{\sigma}$ & 0.34 & 0.71 & 1.2 & --\textsuperscript{$\ddagger$} & --\textsuperscript{$\ddagger$} & --\textsuperscript{$\ddagger$} & 0.84 & 2.5 & 7.3 \\
		\gls{gp} credible interval & 0.089 & 0.23 & 0.51 & 0.47\textsuperscript{$\S$} & 1.8\textsuperscript{$\S$} & 6.2\textsuperscript{$\S$} & 0.47 & 1.8 & 6.2 \\
		\bottomrule
	\end{tabular}
	
	\vspace{2pt}
	{\footnotesize \textsuperscript{$\dagger$}Extrapolated from $5$ of the $M$ fold-out models.} 
	
	{\footnotesize \textsuperscript{$\ddagger$}Intractable as it requires hyperparameters estimated on the augmented dataset for every candidate output value.} 
	
	{\footnotesize \textsuperscript{$\S$}Coincides with the full-data setting.}
\end{table}

Table~\ref{tab:cost} lists the computation times of the considered \gls{cp} variants. 
For each variant, the computation times are reported only for the different training dataset sizes and hyperparameter estimation settings, as they do not depend on the significance level and differ only slightly between the motors.
In the independent and full-data settings, where the hyperparameters are estimated once, the cross-\gls{cp} intervals follow from the closed-form expressions of Section~\ref{sec:closed-form} in less than $0.6$\,s, such that the total cost is dominated by the hyperparameter estimation.
The independent setting is the cheapest, since the hyperparameters are estimated on only $\lfloor M/3 \rfloor$ designs.
The scale function $\widehat{\eta}$ increases the total cost by a factor of about two to three compared to $\widehat{\sigma}$, since it additionally requires the nested residuals and the hyperparameter estimation of the auxiliary \gls{gp}.
Full \gls{cp}/$\widehat{\sigma}$ is computed exactly as in \cite{papadopoulos2024guaranteed} and, in our implementation, requires up to $1.1$\,s additional computation time compared to J+/$\widehat{\sigma}$.
Since these two variants produce the exact same prediction interval (see Appendix~\ref{app:equivalence}), only J+/$\widehat{\sigma}$ is considered in the following.
In the refitted setting, CV+ requires $K = 10$ hyperparameter estimations of the base \gls{gp}, plus another $K=10$ for $\widehat{\eta}$ due to the auxiliary \gls{gp} model, resulting in computation times of up to $51$\,s for CV+/$\widehat{\sigma}$ and $2$\,min for CV+/$\widehat{\eta}$.
In contrast, refitted J+ requires $M$ hyperparameter estimations, with computation times up to $52$\,min for J+/$\widehat{\sigma}$ and $2$\,h for J+/$\widehat{\eta}$. 
Refitted J+ is therefore impractical and not considered in the following.
The refitted full \gls{cp}/$\widehat{\sigma}$ is altogether intractable and also not considered further.

\subsection{Coverage and efficiency of prediction intervals}
\label{sec:galfer-coverage}
For conciseness, this section presents results only for Motor~A.
The corresponding results for Motor~B and Motor~C are shown in Appendix~\ref{app:motorBC}.

The empirical coverage on the test designs is estimated by the fraction of the test designs for which the true output lies within the prediction interval.
The efficiency of a prediction interval is quantified by the mean Winkler score~\cite{gneiting2007strictly}
\begin{equation}
	\label{eq:winkler}
	W_\alpha = \frac{1}{N_\text{test}} \sum_{i=1}^{N_\text{test}} \left[ U_i - L_i + \frac{2}{\alpha} \left(L_i - y^*_i\right)_+ + \frac{2}{\alpha} \left(y^*_i - U_i\right)_+ \right],
\end{equation}
where $\widehat{C}_{1-\alpha}\left(\mathbf{x}^*_i\right) = \left[L_i, U_i\right]$, $i=1,\dots,N_{\text{test}}$, and $(\cdot)_+ = \max\{\cdot, 0\}$.
The score rewards narrow intervals and penalizes non-covered outputs in proportion to their distance from the interval.
For comparable coverage, a lower score indicates a more efficient interval.

\begin{figure}[pos=t!]
	\centering
	\includegraphics[width=1\textwidth]{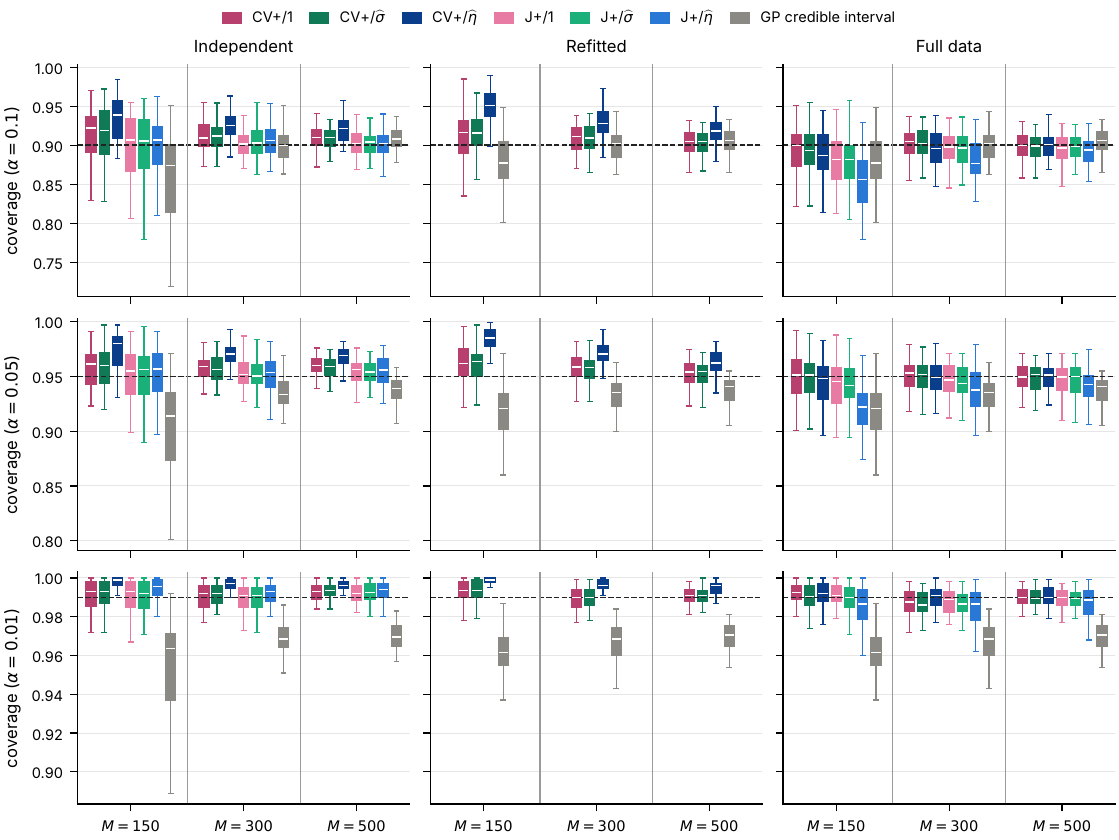}
	\caption{Empirical coverage for the von Mises stress of Motor~A over $50$ repetitions, for the significance levels $\alpha = 0.1$ (top), $0.05$ (middle), and $0.01$ (bottom), the independent (left), refitted (middle), and full-data (right) settings, and the training dataset sizes $M \in \{150, 300, 500\}$. The dashed lines mark the nominal coverage $1 - \alpha$. In the refitted setting, the J+ variants are omitted due to their impractical computational cost.}
	\label{fig:cov-box-A}
\end{figure}

\begin{figure}[pos=t!]
	\centering
	\includegraphics[width=1\textwidth]{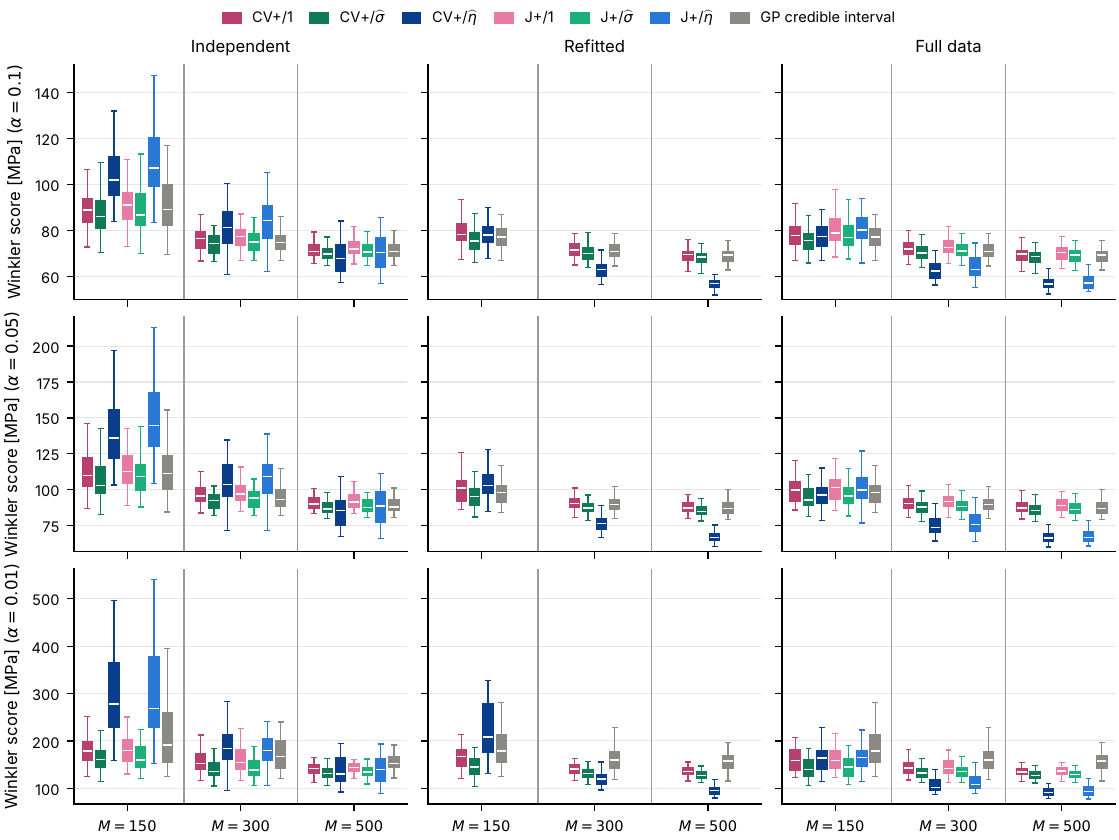}
	\caption{Winkler score (in MPa) for the von Mises stress of Motor~A over $50$ repetitions, for the significance levels $\alpha = 0.1$ (top), $0.05$ (middle), and $0.01$ (bottom), the independent (left), refitted (middle), and full-data (right) settings, and the training dataset sizes $M \in \{150, 300, 500\}$. In the refitted setting, the J+ variants are omitted due to their impractical computational cost.}
	\label{fig:wk-box-A}
\end{figure}

The empirical coverage and interval efficiency results for all considered cross-\gls{cp} variants, as well as for the \gls{gp} credible intervals, are respectively shown in Figures~\ref{fig:cov-box-A} and~\ref{fig:wk-box-A}. 
We analyze them in tandem.
Starting with the full-data setting, all variants show undercoverage for some combination of training dataset size and significance level, which is to be expected due to the data leakage that occurs in this case.
Undercoverage is more severe for the $\widehat{\eta}$-based variants and $M = 150$, since both the base and auxiliary \gls{gp} hyperparameters are estimated on the same few designs that are subsequently used for calibration, which renders the \gls{cv} residuals (\gls{loo} residuals for J+), hence also the nonconformity scores, optimistically small.
The J+/$\widehat{\eta}$ variant undercovers consistently in this setting. 
On the other hand, CV+/$\widehat{\eta}$ is the most efficient option for $M \geq 300$.

Moving to the two guarantee-preserving settings, all \gls{cp} variants attain the nominal coverage on average irrespective of significance level or training dataset size, up to the Monte Carlo error for 50 repetitions.
The CV+ variants, especially CV+/$\widehat{\eta}$, are conservative and overcover, while the J+ variants remain closer to the target coverage.
However, there is an important difference between the independent and refitted settings.
Namely, in the independent setting, the overcoverage of CV+/$\widehat{\eta}$ is combined with either very inefficient or too widely variable intervals, as indicated by the corresponding Winkler scores. 
Notably, J+/$\widehat{\eta}$ follows a similar pattern.
Conversely, in the refitted setting and for $M \geq 300$, CV+/$\widehat{\eta}$ is also the most efficient option despite its conservative coverage.

A number of general comments can be made in addition.
First, the J+ variants are not more efficient than their CV+ counterparts, despite being generally less conservative in terms of coverage.
Second, $\widehat{\sigma}$-normalization improves the efficiency only moderately compared to $u \equiv 1$.
Third, the learned scale function $\widehat{\eta}$ consistently offers no advantage for the smallest training dataset size $M = 150$, particularly for $\alpha = 0.01$.
In this case, even a single disproportionately large nonconformity score widens the intervals at all test designs, e.g., if the scale function $\widehat{\eta}_{-k}$ of a poorly trained auxiliary \gls{gp} underestimates the error magnitude at a calibration point.
The learned scale function therefore requires sufficient training data to pay off.
Fourth, the \gls{gp} credible intervals undercover in most cases, particularly for the smaller training datasets and larger target coverages.
At the same time, they remain competitive in terms of the Winkler score. 
This is due to the fact that the missed outputs lie not far outside the intervals, hence, the reduced interval width compensates for the miss penalty. 
The Winkler score is therefore meaningful only for comparing intervals with valid coverage.
Fifth, the independent setting yields larger Winkler scores than the refitted setting for all variants, since the \gls{gp} surrogate is trained on fewer designs and its hyperparameters are estimated on only $\lfloor M/3 \rfloor$ designs.
Finally, we note that the spread of the coverage and interval efficiency results over the repetitions decreases considerably with the training dataset size in nearly all cases.

\begin{figure}[pos=t!]
	\centering
	\includegraphics[width=1\textwidth]{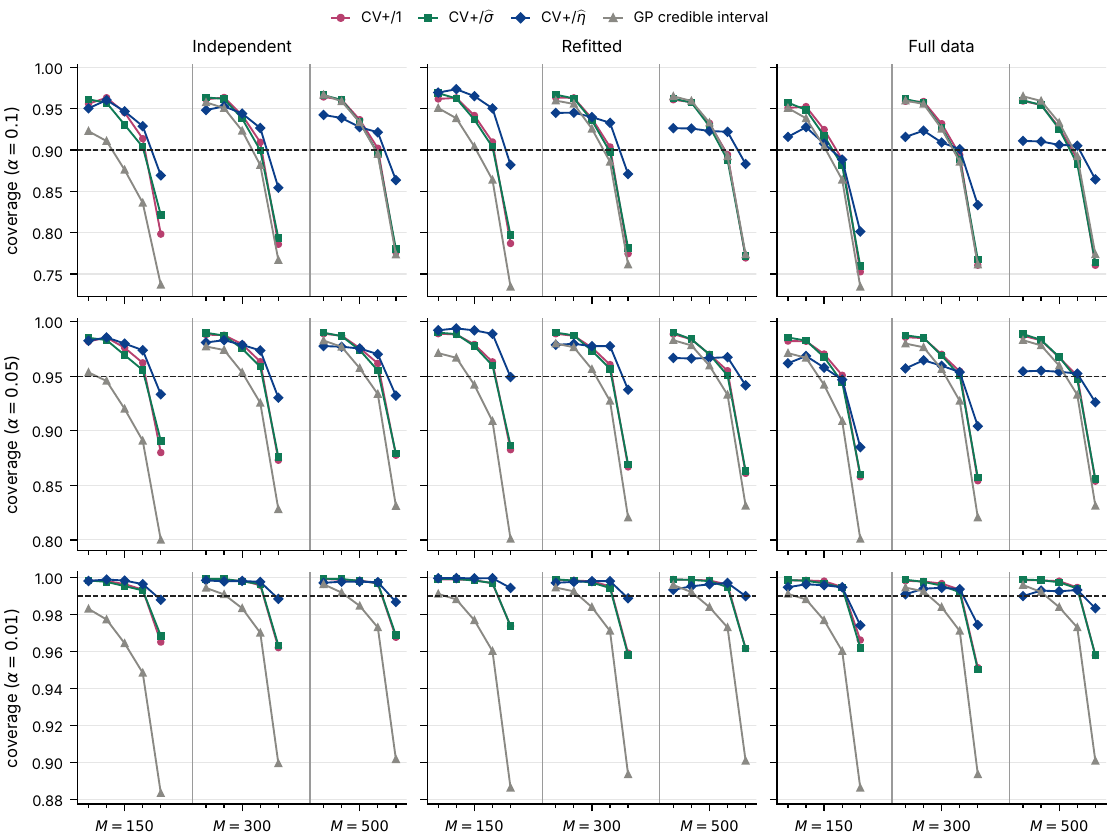}
	\caption{Coverage per quintile $Q_1, \dots, Q_5$ of the true von Mises stress of Motor~A (from left to right within each training dataset size $M \in \{150, 300, 500\}$), averaged over $50$ repetitions, for the significance levels $\alpha = 0.1$ (top), $0.05$ (middle), and $0.01$ (bottom) and the independent (left), refitted (middle), and full-data (right) settings. The J+ variants behave similarly to their CV+ counterparts and are omitted for clarity.}
	\label{fig:local-A}
\end{figure}

We additionally assess the local prediction interval adaptivity provided by each \gls{cp} variant, by grouping the test designs into the quintiles $Q_1, \dots, Q_5$ of their true von Mises stress, and estimating the coverage per quintile.
The grouping is independent of the surrogate model and therefore common to all variants and hyperparameter estimation settings.
The local coverage results are presented in Figure~\ref{fig:local-A} and show that the marginal coverage conceals a systematic dependence on the von Mises stress.
In particular, for all variants that are not scaled by $\widehat{\eta}$, including the \gls{gp} credible intervals, the coverage decreases considerably from $Q_1$ to $Q_5$, i.e., the low-stress designs are overcovered and the high-stress designs are undercovered.
This pattern persists for all hyperparameter estimation settings, training dataset sizes, and significance levels.
This is consistent with Section~\ref{sec:cross-cp-prelim}, since the coverage guarantees are marginal and do not extend to subsets of the data.
Neither the nearly constant intervals of CV+/$1$ nor the ones obtained after normalization 
by $\widehat{\sigma}$ capture the input-dependent variation in the surrogate's prediction error, which is larger for the high-stress designs of Motor~A\footnote{The opposite holds for Motor~B, i.e., the surrogate errors are larger for low-stress designs and the local coverage pattern is inverted, see Figure~\ref{fig:local-B}.}.
In fact, CV+/$1$ and CV+/$\widehat{\sigma}$ provide almost identical local coverages. 
The \gls{gp} credible intervals exhibit the most severe local undercoverage overall.
In contrast, the learned scale function $\widehat{\eta}$ yields considerably flatter coverage profiles, with worst-case coverages that are much closer to the nominal, even preserving it in some cases.
Note that, for Motor~A, $Q_5$ contains the designs closest to or above the design limit, therefore, local undercoverage in this quintile directly affects design screening, see Section~\ref{sec:galfer-screening}.

\subsection{Design screening}
\label{sec:galfer-screening}
Again for conciseness, this section presents results for Motor~A only.
The corresponding results for Motor~B are presented in Appendix~\ref{app:screeningB}.
Motor~C is not considered in the screening study, since only $0.2\,\%$ of its designs violate the design limit (see Table~\ref{tab:galfer}).

Each test design is treated as not yet simulated and screened against the design limit $\text{VM} \leq 455\,\text{MPa}$ using its prediction interval $\widehat{C}_{1-\alpha}\left(\mathbf{x}^*\right) = [L, U]$.
A candidate design is admitted as feasible if $U \leq 455\,\text{MPa}$, rejected as infeasible if $L > 455\,\text{MPa}$, and labeled as undecided otherwise, in which case a \gls{fea} simulation is warranted.
An infeasible design can only be admitted, and a feasible design can only be rejected, if the true von Mises stress lies outside its prediction interval.
The share of undecided designs quantifies the additional simulation effort. 
The miss rate, i.e., the share of infeasible designs that are wrongly admitted, quantifies the screening risk. 
The share of feasible designs that are wrongly rejected quantifies the loss of potentially good designs.
We also consider screening based on the \gls{gp} predictive mean alone, where a design is admitted if $\widehat{\mu}\left(\mathbf{x}^*\right) \leq 455\,\text{MPa}$ and rejected otherwise, with no undecided designs.

Note that the J+ variants are not included in the screening study. 
In the refitted setting, they are computationally impractical (see Section~\ref{sec:galfer-accuracy-cost}). 
In the independent and full-data settings, they yield results similar to their CV+ counterparts, i.e., slightly fewer undecided designs at the price of slightly higher miss rates, in line with their less conservative coverage (see Figure~\ref{fig:cov-box-A}).

\begin{table}[pos=t!]
	\caption{Design screening of Motor~A against the limit $\text{VM} \leq 455\,\text{MPa}$: share of undecided test designs, miss rate, i.e., share of the infeasible test designs that are wrongly admitted, and share of the feasible test designs that are wrongly rejected (in \%, pooled over $50$ repetitions), for the three hyperparameter estimation settings, the training dataset sizes $M \in \{150, 300, 500\}$, and the significance levels $\alpha \in \{0.1, 0.05, 0.01\}$. The \gls{gp} mean admits or rejects every design and does not depend on $\alpha$. In the refitted setting, the \gls{gp} credible interval and the \gls{gp} mean coincide with the full-data setting. The J+ variants are omitted, as they are computationally impractical in the refitted setting and yield results similar to their CV+ counterparts in the independent and full-data settings.}
	\label{tab:screening-A}
	\centering
	\footnotesize
	\setlength{\tabcolsep}{4pt}
	\begin{tabular}{@{}llccccccccc@{}}
		\toprule
		& & \multicolumn{3}{c}{Independent} & \multicolumn{3}{c}{Refitted} & \multicolumn{3}{c}{Full data} \\
		\cmidrule(lr){3-5} \cmidrule(lr){6-8} \cmidrule(l){9-11}
		$M$ & Variant & $\alpha = 0.1$ & $0.05$ & $0.01$ & $\alpha = 0.1$ & $0.05$ & $0.01$ & $\alpha = 0.1$ & $0.05$ & $0.01$ \\
		\midrule
		\multicolumn{11}{@{}l}{\emph{Wrongly admitted infeasible designs (miss rate) [\%]}} \\
		\midrule
		\multirow{5}{*}{$150$} & CV+/$1$ & $2.35$ & $1.20$ & $0.31$ & $1.99$ & $0.85$ & $0.08$ & $2.37$ & $1.03$ & $0.09$ \\
		& CV+/$\widehat{\sigma}$ & $2.24$ & $1.07$ & $0.26$ & $1.91$ & $0.79$ & $0.10$ & $2.34$ & $1.00$ & $0.13$ \\
		& CV+/$\widehat{\eta}$ & $1.53$ & $0.72$ & $0.10$ & $0.97$ & $0.22$ & $0.04$ & $1.95$ & $0.96$ & $0.09$ \\
		& \gls{gp} credible interval & $3.48$ & $2.57$ & $1.32$ & $2.62$ & $1.64$ & $0.62$ & $2.62$ & $1.64$ & $0.62$ \\
		& \gls{gp} mean & \multicolumn{3}{c}{$19.9$} & \multicolumn{3}{c}{$17.5$} & \multicolumn{3}{c}{$17.5$} \\
		\cmidrule(l){2-11}
		\multirow{5}{*}{$300$} & CV+/$1$ & $1.53$ & $0.58$ & $0.10$ & $1.67$ & $0.53$ & $0.07$ & $1.85$ & $0.67$ & $0.10$ \\
		& CV+/$\widehat{\sigma}$ & $1.67$ & $0.61$ & $0.14$ & $1.65$ & $0.56$ & $0.09$ & $1.84$ & $0.71$ & $0.12$ \\
		& CV+/$\widehat{\eta}$ & $1.07$ & $0.46$ & $0.07$ & $0.63$ & $0.23$ & $0.01$ & $1.24$ & $0.48$ & $0.05$ \\
		& \gls{gp} credible interval & $2.08$ & $1.27$ & $0.45$ & $2.00$ & $1.09$ & $0.35$ & $2.00$ & $1.09$ & $0.35$ \\
		& \gls{gp} mean & \multicolumn{3}{c}{$17.2$} & \multicolumn{3}{c}{$16.3$} & \multicolumn{3}{c}{$16.3$} \\
		\cmidrule(l){2-11}
		\multirow{5}{*}{$500$} & CV+/$1$ & $1.59$ & $0.52$ & $0.05$ & $1.65$ & $0.53$ & $0.07$ & $1.73$ & $0.56$ & $0.08$ \\
		& CV+/$\widehat{\sigma}$ & $1.63$ & $0.54$ & $0.04$ & $1.68$ & $0.48$ & $0.09$ & $1.84$ & $0.53$ & $0.10$ \\
		& CV+/$\widehat{\eta}$ & $1.15$ & $0.39$ & $0.07$ & $0.80$ & $0.34$ & $0.03$ & $1.11$ & $0.44$ & $0.04$ \\
		& \gls{gp} credible interval & $1.81$ & $0.92$ & $0.35$ & $1.59$ & $0.85$ & $0.31$ & $1.59$ & $0.85$ & $0.31$ \\
		& \gls{gp} mean & \multicolumn{3}{c}{$16.2$} & \multicolumn{3}{c}{$15.5$} & \multicolumn{3}{c}{$15.5$} \\
		\midrule
		\multicolumn{11}{@{}l}{\emph{Wrongly rejected feasible designs [\%]}} \\
		\midrule
		\multirow{5}{*}{$150$} & CV+/$1$ & $0.32$ & $0.14$ & $0.01$ & $0.35$ & $0.12$ & $0.01$ & $0.45$ & $0.18$ & $0.02$ \\
		& CV+/$\widehat{\sigma}$ & $0.34$ & $0.14$ & $0.01$ & $0.34$ & $0.14$ & $0.01$ & $0.47$ & $0.20$ & $0.01$ \\
		& CV+/$\widehat{\eta}$ & $0.20$ & $0.08$ & $0.00$ & $0.11$ & $0.03$ & $0.00$ & $0.28$ & $0.11$ & $0.01$ \\
		& \gls{gp} credible interval & $0.58$ & $0.40$ & $0.18$ & $0.53$ & $0.37$ & $0.14$ & $0.53$ & $0.37$ & $0.14$ \\
		& \gls{gp} mean & \multicolumn{3}{c}{$3.3$} & \multicolumn{3}{c}{$3.0$} & \multicolumn{3}{c}{$3.0$} \\
		\cmidrule(l){2-11}
		\multirow{5}{*}{$300$} & CV+/$1$ & $0.30$ & $0.15$ & $0.01$ & $0.39$ & $0.20$ & $0.03$ & $0.42$ & $0.21$ & $0.05$ \\
		& CV+/$\widehat{\sigma}$ & $0.32$ & $0.15$ & $0.02$ & $0.39$ & $0.18$ & $0.03$ & $0.42$ & $0.21$ & $0.04$ \\
		& CV+/$\widehat{\eta}$ & $0.21$ & $0.08$ & $0.01$ & $0.12$ & $0.04$ & $0.01$ & $0.18$ & $0.08$ & $0.01$ \\
		& \gls{gp} credible interval & $0.42$ & $0.29$ & $0.13$ & $0.44$ & $0.32$ & $0.14$ & $0.44$ & $0.32$ & $0.14$ \\
		& \gls{gp} mean & \multicolumn{3}{c}{$2.8$} & \multicolumn{3}{c}{$2.6$} & \multicolumn{3}{c}{$2.6$} \\
		\cmidrule(l){2-11}
		\multirow{5}{*}{$500$} & CV+/$1$ & $0.35$ & $0.19$ & $0.02$ & $0.39$ & $0.21$ & $0.02$ & $0.41$ & $0.22$ & $0.02$ \\
		& CV+/$\widehat{\sigma}$ & $0.34$ & $0.19$ & $0.02$ & $0.39$ & $0.21$ & $0.02$ & $0.41$ & $0.22$ & $0.02$ \\
		& CV+/$\widehat{\eta}$ & $0.17$ & $0.06$ & $0.01$ & $0.10$ & $0.03$ & $0.00$ & $0.13$ & $0.05$ & $0.00$ \\
		& \gls{gp} credible interval & $0.39$ & $0.27$ & $0.14$ & $0.40$ & $0.27$ & $0.12$ & $0.40$ & $0.27$ & $0.12$ \\
		& \gls{gp} mean & \multicolumn{3}{c}{$2.5$} & \multicolumn{3}{c}{$2.5$} & \multicolumn{3}{c}{$2.5$} \\
		\midrule
		\multicolumn{11}{@{}l}{\emph{Undecided designs [\%]}} \\
		\midrule
		\multirow{4}{*}{$150$} & CV+/$1$ & $21.8$ & $29.0$ & $48.6$ & $19.2$ & $26.7$ & $48.8$ & $17.4$ & $24.2$ & $43.7$ \\
		& CV+/$\widehat{\sigma}$ & $22.3$ & $28.9$ & $45.3$ & $19.0$ & $25.7$ & $43.4$ & $17.1$ & $23.3$ & $39.4$ \\
		& CV+/$\widehat{\eta}$ & $30.2$ & $41.4$ & $70.8$ & $24.6$ & $34.1$ & $63.2$ & $20.2$ & $26.2$ & $46.1$ \\
		& \gls{gp} credible interval & $18.4$ & $21.8$ & $28.6$ & $16.3$ & $19.4$ & $25.6$ & $16.3$ & $19.4$ & $25.6$ \\
		\cmidrule(l){2-11}
		\multirow{4}{*}{$300$} & CV+/$1$ & $18.5$ & $24.4$ & $42.4$ & $16.8$ & $22.7$ & $38.1$ & $16.2$ & $21.8$ & $36.3$ \\
		& CV+/$\widehat{\sigma}$ & $18.2$ & $23.9$ & $38.9$ & $16.7$ & $22.3$ & $35.9$ & $16.1$ & $21.4$ & $33.9$ \\
		& CV+/$\widehat{\eta}$ & $23.9$ & $32.2$ & $54.5$ & $20.2$ & $25.7$ & $39.2$ & $18.5$ & $23.0$ & $32.5$ \\
		& \gls{gp} credible interval & $17.1$ & $20.3$ & $26.6$ & $15.9$ & $19.0$ & $25.0$ & $15.9$ & $19.0$ & $25.0$ \\
		\cmidrule(l){2-11}
		\multirow{4}{*}{$500$} & CV+/$1$ & $16.8$ & $23.4$ & $40.2$ & $15.8$ & $21.1$ & $37.7$ & $15.5$ & $20.6$ & $36.3$ \\
		& CV+/$\widehat{\sigma}$ & $16.6$ & $22.6$ & $38.5$ & $15.7$ & $20.9$ & $36.0$ & $15.4$ & $20.4$ & $35.0$ \\
		& CV+/$\widehat{\eta}$ & $21.3$ & $27.4$ & $42.5$ & $19.1$ & $23.4$ & $33.1$ & $18.2$ & $22.2$ & $30.8$ \\
		& \gls{gp} credible interval & $16.5$ & $19.6$ & $25.7$ & $15.9$ & $18.9$ & $24.7$ & $15.9$ & $18.9$ & $24.7$ \\
		\bottomrule
	\end{tabular}
\end{table}

The design screening results for Motor~A are listed in Table~\ref{tab:screening-A} for all hyperparameter estimation settings, training dataset sizes, and significance levels.
As can be observed, screening based on the \gls{gp} predictive mean alone is unreliable, as it admits $15.5$ to $19.9\,\%$ of the infeasible designs, while also rejecting $2.5$ to $3.3\,\%$ of the feasible designs.
In contrast, the cross-\gls{cp} variants reduce the miss rate substantially, i.e., by a factor of at least $7$ for $\alpha = 0.1$ and at least $60$ for $\alpha = 0.01$, and reject less than $0.5\,\%$ of the feasible designs.
The price of this reliability is the share of undecided designs, which must be simulated with \gls{fea}.
This share lies between $15$ and $30\,\%$ for $\alpha = 0.1$ and increases to $31$ to $71\,\%$ for $\alpha = 0.01$, depending on the available training data and the hyperparameter estimation setting.
The significance level therefore controls the trade-off between screening risk and simulation effort.
Comparing the hyperparameter estimation settings, the independent setting yields the most undecided designs, since the surrogate is trained on smaller training datasets. 
In contrast, the full-data setting yields the fewest undecided designs, however, at the price of higher miss rates, which is in line with its marginal undercoverage shown in Figure~\ref{fig:cov-box-A}.

In accordance with the local coverage results of Section~\ref{sec:galfer-coverage}, CV+/$\widehat{\eta}$ yields the lowest miss rate among the cross-\gls{cp} variants in nearly all cases, and consistently for $\alpha \geq 0.05$.
The miss rate improvement is particularly pronounced in the refitted setting.
However, this comes at the cost of more undecided designs, except for $\alpha=0.01$ and larger training datasets.
Interestingly, the \gls{gp} credible intervals generally leave the fewest designs undecided.
However, due to their undercoverage of the high-stress designs (see Figure~\ref{fig:local-A}), their miss rates are generally higher than those of the cross-\gls{cp} methods, especially for $\alpha \leq 0.05$, while the same is true for the wrongly rejected designs.

\section{Summary and conclusions}
\label{sec:conclusion}
This work addressed the challenge of reliable predictive \gls{uq} of \gls{gp} surrogates in small-data settings, where the available data are needed for both model training and prediction interval calibration.
To that end, we combined the CV+ cross-\gls{cp} variant, including the J+ variant that follows from it, with \gls{gp} regression. 
We additionally considered two scale functions for locally adaptive prediction intervals, i.e., the \gls{gp} predictive standard deviation $\widehat{\sigma}$ and a learned scale function $\widehat{\eta}$, given by an auxiliary \gls{gp} trained on nested \gls{cv} log-residuals.
For fixed hyperparameters, we exploited known closed-form expressions for fold-out \glspl{gp} and extended them to nested \gls{cv} residuals, such that all fold-out quantities of the  CV+/$\widehat{\eta}$ and J+/$\widehat{\eta}$ variants are available in closed form and their locally adaptive \gls{cp} intervals are obtained at the $\mathcal{O}(M^3)$ cost of a single \gls{gp}, instead of $\mathcal{O}(K^2 M^3)$ and $\mathcal{O}(M^5)$, respectively.
We also analyzed how the hyperparameter estimation affects the \gls{cp} coverage guarantees, distinguishing between independently estimated, refitted, and full-data hyperparameters, where the latter, although common in practice, voids the guarantees.
In addition, we proved that, for independently estimated hyperparameters, the J+/$\widehat{\sigma}$ interval coincides with the full \gls{cp} set of Papadopoulos~\cite{papadopoulos2024guaranteed} with studentized \gls{loo} residuals, such that J+/$\widehat{\sigma}$ guarantees the nominal coverage $1-\alpha$ instead of the general $1-2\alpha$, which was confirmed numerically.

The methods were applied to the data-driven design of three traction motors described in a publicly available dataset, focusing on the von Mises stress output and its design limit.
The numerical studies included different training dataset sizes, significance levels, and hyperparameter estimation settings.
With hyperparameters estimated once, the cross-conformal intervals of all test designs were obtained within seconds, whereas refitted CV+ required up to $2$\,min and refitted J+ up to $2$\,h, rendering the latter impractical.
In the guarantee-preserving independent and refitted settings, all cross-conformal variants attained the nominal coverage on average, while the full-data setting led to undercoverage, as also did the \gls{gp} credible intervals.
Normalization by $\widehat{\sigma}$ improved the interval efficiency only moderately compared to unnormalized scores, since $\widehat{\sigma}$ reflects the density of the training inputs but not the local magnitude of the surrogate error.
In contrast, provided sufficient training data (in this case, $M \geq 300$), the learned scale function $\widehat{\eta}$ resulted in considerably more efficient intervals across all motors in the refitted and full-data settings.
Importantly, $\widehat{\eta}$ also largely removed the systematic stress dependence of the local coverage.

These properties carried over to design screening against the von Mises stress limit.
Screening based only on the GP predictive mean wrongly admitted up to $20\,\%$ of the infeasible designs.
The cross-conformal intervals reduced the miss rate substantially, albeit at the cost of a share of undecided designs to be simulated.
Moreover, the CV+/$\widehat{\eta}$ variant allocated the simulation effort according to the local surrogate error.
That is, for Motor~A, where the errors were largest near the design limit, its locally wider prediction intervals resulted in the largest reduction of the miss rate.
For Motor~B, where the errors near the limit were small, the locally narrower prediction intervals reduced the share of undecided designs by up to one half.

Some practical recommendations can be drawn from these results.
First, if the hyperparameters must be estimated from a small dataset, refitted CV+ is preferable to reserving part of the budget for a pilot dataset, at a moderate computational cost.
Second, the learned scale function $\widehat{\eta}$ is recommended once a few hundred training data are available and preferably in the refitted setting, whereas for smaller datasets and small significance levels, normalization by $\widehat{\sigma}$ or unnormalized scores are the safer choice.
Third, the full-data setting yields reasonable results for sufficiently large datasets, but without any guarantee.
Finally, the \gls{gp} credible intervals and the \gls{gp} predictive mean alone should not be relied upon for safety-relevant decisions.

The present work also has limitations that point to future research.
First, the coverage guarantees are marginal, and a residual local undercoverage remained even for the $\widehat{\eta}$-based cross-\gls{cp} variants.
In particular, marginal coverage does not bound the miss rate, i.e., the probability of admitting a design given that it is infeasible.
Guarantees of this type require class-conditional (Mondrian) \gls{cp}~\cite{vovk2005algorithmic} or conformal selection~\cite{jin2023selection}, while conditional or group-wise coverage~\cite{vovk2012conditional, gibbs2025conformal, guan2023localized} offers a further possibility.
Second, screening against a single design limit is a one-sided decision, since only the upper (lower) interval bound enters the admission (rejection) rule.
One-sided conformal bounds would therefore be more efficient than the two-sided intervals used here.
Third, the guarantees rely on the exchangeability of training and candidate designs, which is violated if the candidates are generated by an optimizer or lie outside the sampled design space.
Weighted \gls{cp} under covariate shift~\cite{tibshirani2019conformal} could address this case.

Other possible extensions are the joint treatment of multiple outputs and design limits~\cite{dheur2025unified, messoudi2021copula}, or the use of the undecided designs as candidates for active learning~\cite{moustapha2022active}, such that the simulation effort is spent where the screening decision is most uncertain.
Moreover, the equivalence of J+ and full \gls{cp} with studentized residuals likely extends to other models with a predictive standard deviation, e.g., Bayesian linear regression or kernel ridge regression, for which full \gls{cp} is also available in closed form~\cite{nouretdinov2001ridge, burnaev2014efficiency}.
Finally, the cross-\gls{cp} framework for \gls{gp} regression developed in this work can be applied verbatim to hybrid \gls{gp} models~\cite{schobi2015polynomial, manfredi2025hybrid}, for which further numerical studies would be of interest.

\appendix
\counterwithin{equation}{section}
\counterwithin{figure}{section}
\counterwithin{table}{section}
\section{Equivalence of J+/$\widehat{\sigma}$ and full \gls{cp}/$\widehat{\sigma}$ for \gls{gp} regression with independently estimated hyperparameters}
\label{app:equivalence}
\subsection{Proposition and proof}
\begin{proposition}
	\label{prop:jplus-fullcp}
	Let the \gls{gp} hyperparameters $\boldsymbol{\theta}$ be fixed independently of the training and test data, with $g > 0$, and let $\widehat{\sigma}$ be the predictive standard deviation \eqref{eq:gp_var}, which includes the noise variance.
	Then, the J+/$\widehat{\sigma}$ interval coincides with the full \gls{cp} set of~\cite{papadopoulos2024guaranteed} with studentized \gls{loo} residuals as nonconformity scores, i.e., with $\gamma = 2$ in~\cite[Eq.~(19)]{papadopoulos2024guaranteed} (using that paper's definition for $\gamma$).
	Consequently, J+/$\widehat{\sigma}$ guarantees the nominal coverage $1-\alpha$.
\end{proposition}

\begin{pf}
	Let $y$ denote a candidate value for $y^*$.
	For fixed hyperparameters, the outputs $y^{(m)}$ and $y^*$ are jointly Gaussian conditionally on $\mathcal{D}_{-m} = \mathcal{D}_{\text{train}} \setminus \left\{\left(\mathbf{x}^{(m)}, y^{(m)}\right)\right\}$, with conditional means $\widehat{\mu}_{-m}\left(\mathbf{x}^{(m)}\right)$ and $\widehat{\mu}_{-m}\left(\mathbf{x}^*\right)$, and covariance matrix $\begin{bmatrix} a & c \\ c & b \end{bmatrix}$, where $a = \widehat{\sigma}_{-m}^2\left(\mathbf{x}^{(m)}\right)$, $b = \widehat{\sigma}_{-m}^2\left(\mathbf{x}^*\right)$, and $c$ is the predictive covariance.
	With $e_m = y^{(m)} - \widehat{\mu}_{-m}\left(\mathbf{x}^{(m)}\right)$ and $e_* = y - \widehat{\mu}_{-m}\left(\mathbf{x}^*\right)$, the studentized \gls{loo} residuals of data point $m$ and of the test point in the augmented dataset $\mathcal{D}_{\text{train}} \cup \{(\mathbf{x}^*, y)\}$ are proportional to $(b \,e_m - c \,e_*)/\sqrt{b}$ and $(a \,e_* - c \,e_m)/\sqrt{a}$, respectively, with the same proportionality constant.
	A direct computation shows that the absolute value of the former is not smaller than that of the latter if and only if $e_m^2/a \geq e_*^2/b$, i.e., if and only if $y \in \left[\widehat{\mu}_{-m}\left(\mathbf{x}^*\right) \pm s_m\, \widehat{\sigma}_{-m}\left(\mathbf{x}^*\right)\right]$ with $s_m = |e_m|/\sqrt{a}$.
	Hence, $y$ belongs to the full \gls{cp} set if and only if it is contained in at least $\lfloor \alpha (M+1) \rfloor$ of these $M$ intervals.
	Any such $y$ is not smaller than the $\lfloor \alpha (M+1) \rfloor$-th smallest lower endpoint and not larger than the $\lfloor \alpha (M+1) \rfloor$-th largest upper endpoint, i.e., the $\lceil (1-\alpha) (M+1) \rceil$-th smallest upper endpoint, which are the endpoints of the J+/$\widehat{\sigma}$ interval.
	If the $M$ intervals have a common point, the set of values contained in at least $\lfloor \alpha (M+1) \rfloor$ of them is itself an interval with exactly these endpoints. 
	Indeed, $\widehat\mu(\mathbf{x}^*) = \widehat\mu_{-m}(\mathbf{x}^*) + (c/a)\,e_m$, so that $\big(\widehat\mu(\mathbf{x}^*)-\widehat\mu_{-m}(\mathbf{x}^*)\big)^2/b = (c^2/ab)\,e_m^2/a \le e_m^2/a$.
	Therefore, the full-data predictive mean lies in all $M$ intervals, which then always have a common point and 
	the two intervals coincide. \hfill$\square$
\end{pf}

\subsection{Numerical validation}
Proposition~\ref{prop:jplus-fullcp} is validated numerically on the von Mises stress data of Section~\ref{sec:galfer}, using the same $50$ random splits into $N_{\text{test}} = 1000$ test and $M_{\max} = 500$ training designs, the same training dataset sizes $M \in \{150, 300, 500\}$, and the same significance levels $\alpha \in \{0.1, 0.05, 0.01\}$.
In each repetition, $200$ additional reference designs, disjoint from the training and test designs, are drawn uniformly at random from the remaining designs of each motor, and the \gls{gp} hyperparameters are estimated on these reference designs only.
The J+/$\widehat{\sigma}$ interval is then computed with the closed-form expressions of Section~\ref{sec:closed-form}.
The full \gls{cp}/$\widehat{\sigma}$ set of~\cite{papadopoulos2024guaranteed} is computed independently thereof, by augmenting the training dataset with each test design and a candidate output $y$.
Since, for every $m = 1, \dots, M$, the condition that the studentized \gls{loo} residual of data point $m$ is not smaller in absolute value than that of the test point is a quadratic inequality in $y$, the full \gls{cp} set is a finite union of intervals.
This union is obtained exactly by sorting the roots of the $M$ quadratic inequalities and retaining all $y$ that satisfy at least $\lfloor \alpha (M+1) \rfloor$ of them, without any discretization of the candidate outputs.

In total, $3$ motors, $3$ training dataset sizes, $3$ significance levels, and $50$ repetitions with $1000$ test designs each result in $1350$ comparisons and $1.35 \times 10^6$ pairs of intervals.
In all cases, the full \gls{cp} set consisted of a single interval, as predicted by the proof of Proposition~\ref{prop:jplus-fullcp}.
Its endpoints coincided with those of the J+/$\widehat{\sigma}$ interval up to floating-point round-off, with a largest deviation of $1.4 \times 10^{-13}$ times the interval width.
Consequently, both methods yield identical empirical coverages and Winkler scores in every repetition.
Table~\ref{tab:equivalence} lists the mean and standard deviation of the empirical coverage over the $50$ repetitions.
In line with the nominal guarantee $1-\alpha$ of Proposition~\ref{prop:jplus-fullcp}, all mean coverages are close to $1 - \alpha$.
The few values slightly below $1 - \alpha$ deviate by less than $1.6$ standard errors of the mean, i.e., within the Monte Carlo error for $50$ repetitions.

\begin{table}[pos=t!]
	\caption{Empirical coverage (mean $\pm$ standard deviation) of J+/$\widehat{\sigma}$ and full \gls{cp}/$\widehat{\sigma}$ for the von Mises stress over $50$ repetitions, with hyperparameters estimated on $200$ independent reference designs. Both methods yield identical values.}
	\label{tab:equivalence}
	\centering
	\begin{tabular}{@{}llccc@{}}
		\toprule
		Motor & $M$ & $\alpha = 0.1$ & $\alpha = 0.05$ & $\alpha = 0.01$ \\
		\midrule
		\multirow{3}{*}{A} & $150$ & $0.899 \pm 0.028$ & $0.954 \pm 0.018$ & $0.993 \pm 0.007$ \\
		& $300$ & $0.901 \pm 0.020$ & $0.950 \pm 0.016$ & $0.988 \pm 0.007$ \\
		& $500$ & $0.898 \pm 0.019$ & $0.950 \pm 0.013$ & $0.990 \pm 0.005$ \\
		\midrule
		\multirow{3}{*}{B} & $150$ & $0.907 \pm 0.030$ & $0.957 \pm 0.022$ & $0.993 \pm 0.008$ \\
		& $300$ & $0.906 \pm 0.019$ & $0.955 \pm 0.013$ & $0.991 \pm 0.007$ \\
		& $500$ & $0.903 \pm 0.017$ & $0.956 \pm 0.010$ & $0.993 \pm 0.004$ \\
		\midrule
		\multirow{3}{*}{C} & $150$ & $0.901 \pm 0.030$ & $0.954 \pm 0.022$ & $0.993 \pm 0.007$ \\
		& $300$ & $0.902 \pm 0.020$ & $0.950 \pm 0.015$ & $0.990 \pm 0.007$ \\
		& $500$ & $0.901 \pm 0.014$ & $0.950 \pm 0.012$ & $0.989 \pm 0.005$ \\
		\bottomrule
	\end{tabular}
\end{table}

\section{Coverage and interval efficiency results for Motor~B and Motor~C}
\label{app:motorBC}
\begin{figure}[pos=t!]
	\centering
	\includegraphics[width=1\textwidth]{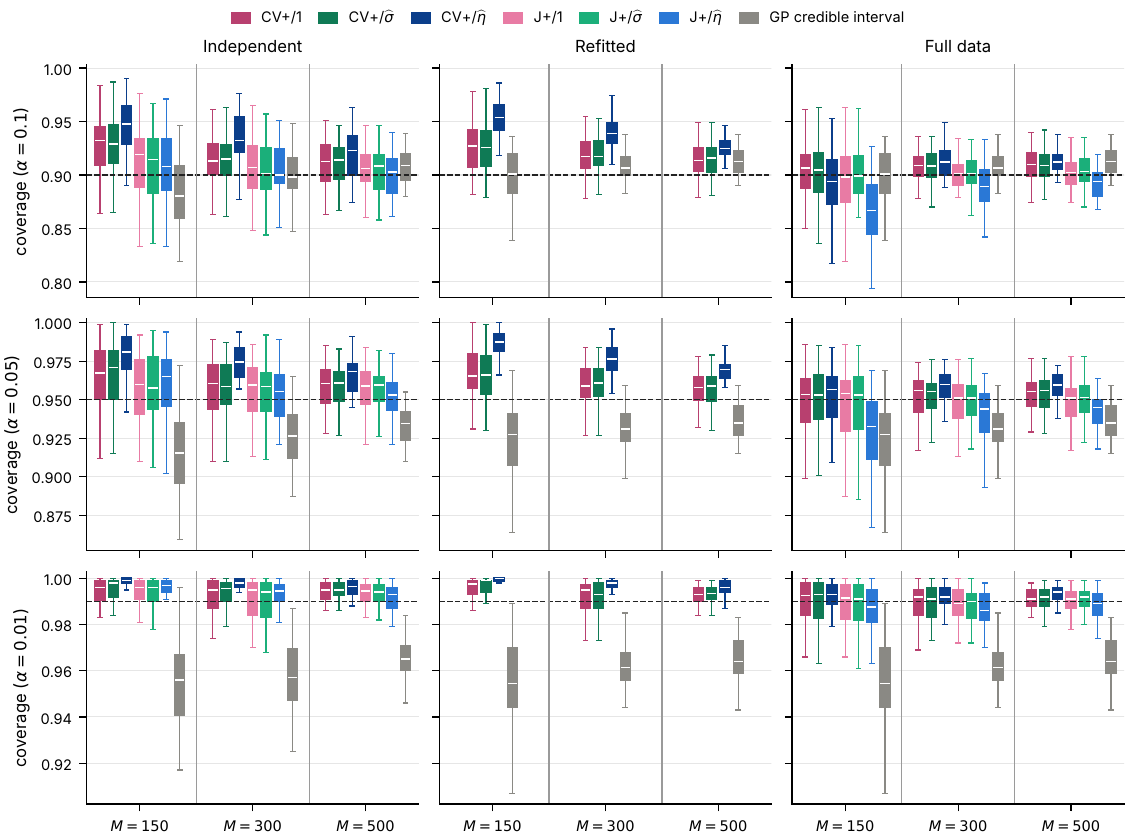}
	\caption{Empirical coverage for the von Mises stress of Motor~B over $50$ repetitions, for the significance levels $\alpha = 0.1$ (top), $0.05$ (middle), and $0.01$ (bottom), the independent (left), refitted (middle), and full-data (right) settings, and the training dataset sizes $M \in \{150, 300, 500\}$. The dashed lines mark the nominal coverage $1 - \alpha$. In the refitted setting, the J+ variants are omitted due to their impractical computational cost.}
	\label{fig:cov-box-B}
\end{figure}

\begin{figure}[pos=t!]
	\centering
	\includegraphics[width=1\textwidth]{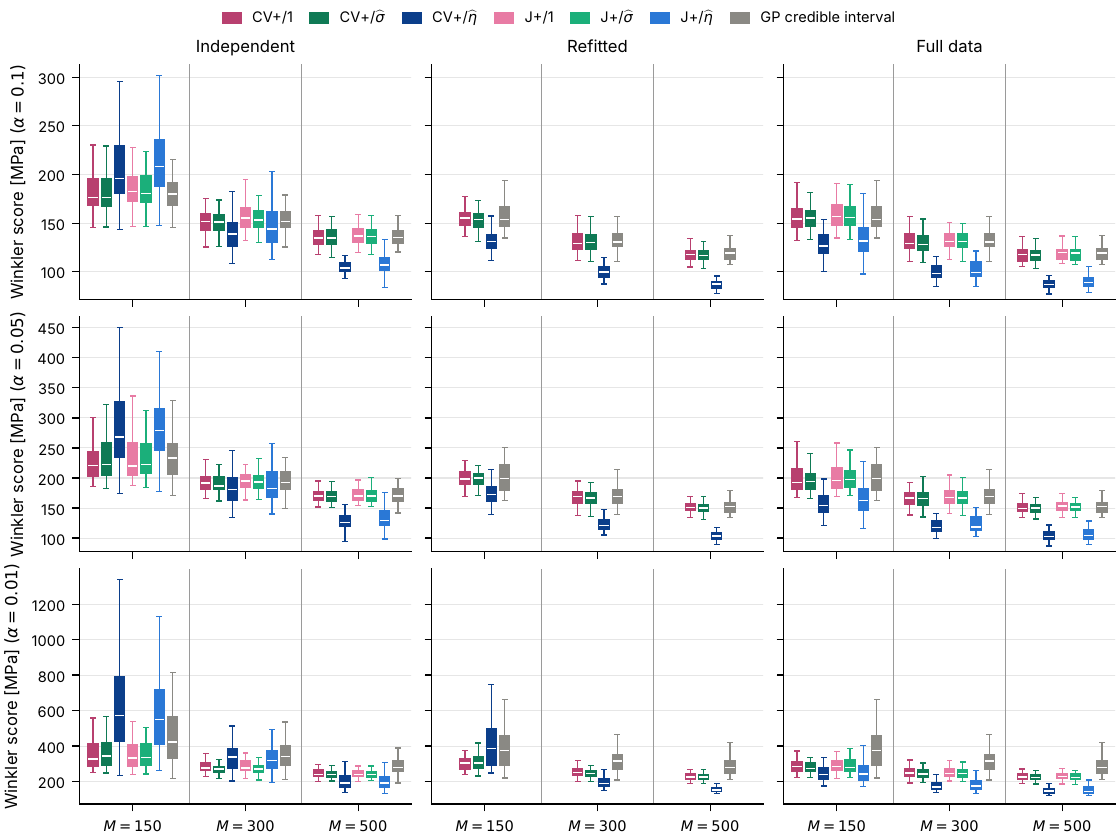}
	\caption{Winkler score (in MPa) for the von Mises stress of Motor~B over $50$ repetitions, for the significance levels $\alpha = 0.1$ (top), $0.05$ (middle), and $0.01$ (bottom), the independent (left), refitted (middle), and full-data (right) settings, and the training dataset sizes $M \in \{150, 300, 500\}$. In the refitted setting, the J+ variants are omitted due to their impractical computational cost.}
	\label{fig:wk-box-B}
\end{figure}

\begin{figure}[pos=t!]
	\centering
	\includegraphics[width=1\textwidth]{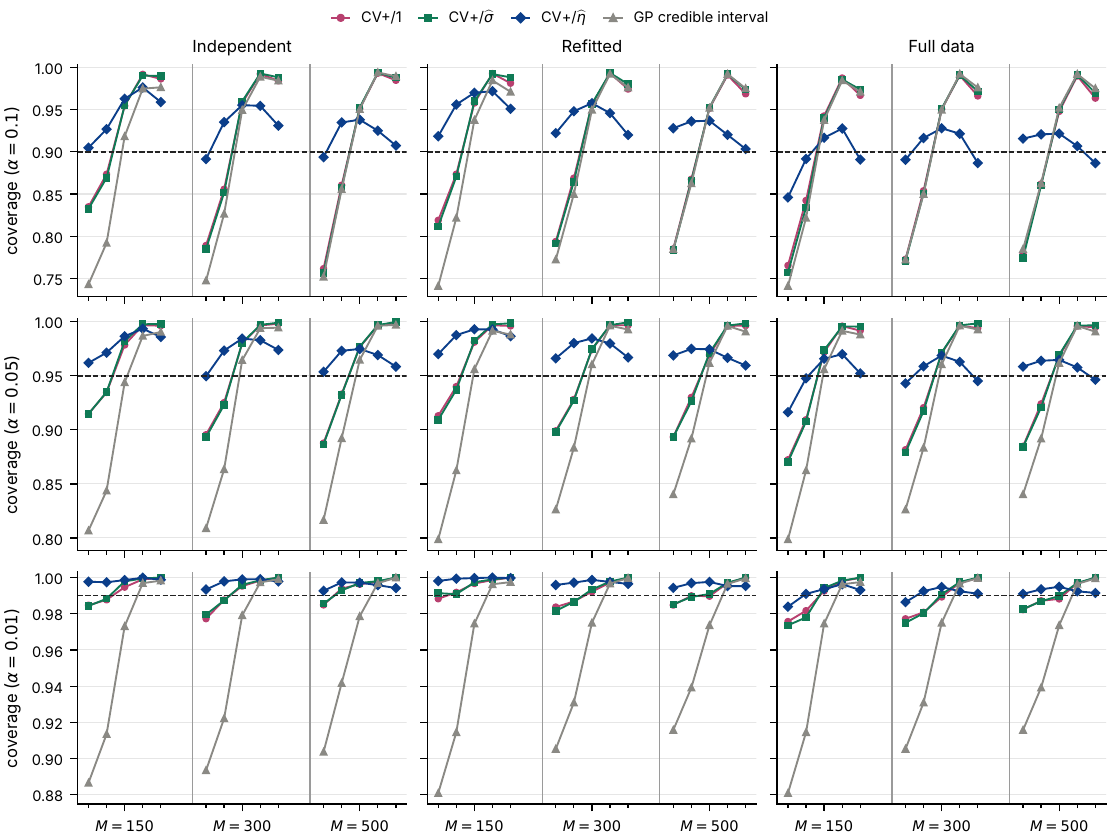}
	\caption{Coverage per quintile $Q_1, \dots, Q_5$ of the true von Mises stress of Motor~B (from left to right within each training dataset size $M \in \{150, 300, 500\}$), averaged over $50$ repetitions, for the significance levels $\alpha = 0.1$ (top), $0.05$ (middle), and $0.01$ (bottom) and the independent (left), refitted (middle), and full-data (right) settings. The J+ variants behave similarly to their CV+ counterparts and are omitted for clarity.}
	\label{fig:local-B}
\end{figure}

\begin{figure}[pos=t!]
	\centering
	\includegraphics[width=1\textwidth]{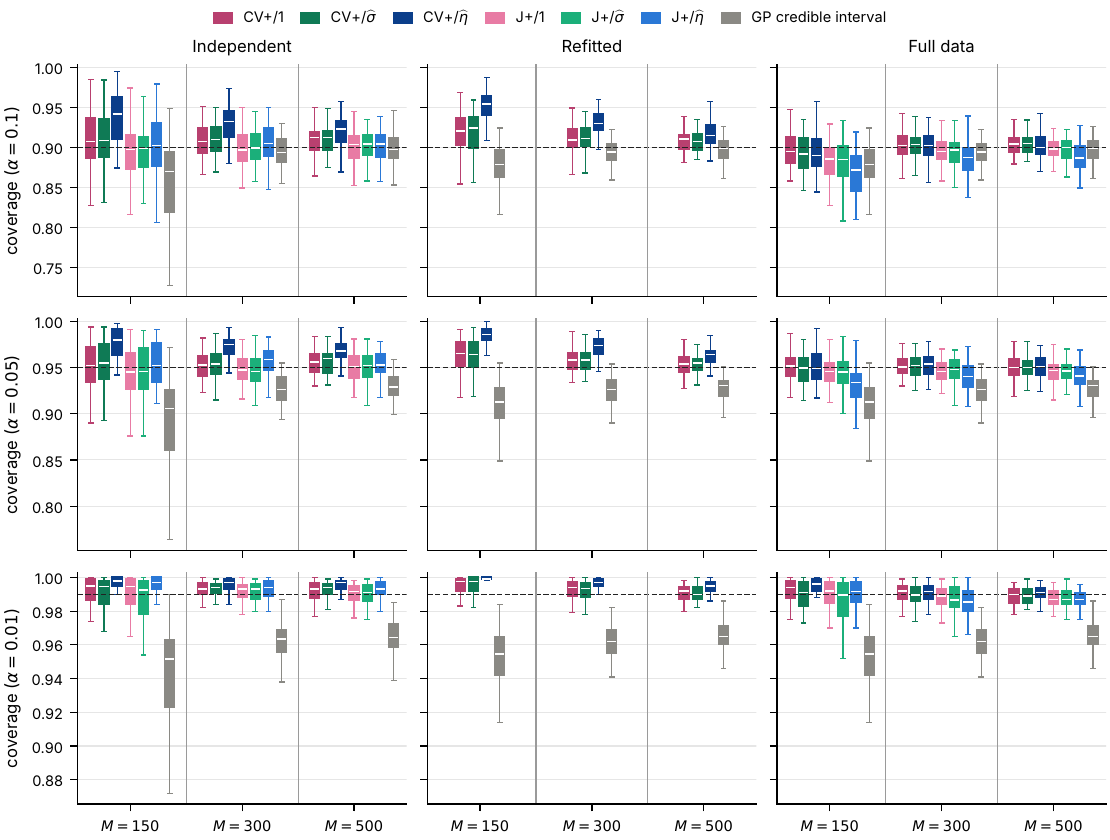}
	\caption{Empirical coverage for the von Mises stress of Motor~C over $50$ repetitions, for the significance levels $\alpha = 0.1$ (top), $0.05$ (middle), and $0.01$ (bottom), the independent (left), refitted (middle), and full-data (right) settings, and the training dataset sizes $M \in \{150, 300, 500\}$. The dashed lines mark the nominal coverage $1 - \alpha$. In the refitted setting, the J+ variants are omitted due to their impractical computational cost.}
	\label{fig:cov-box-C}
\end{figure}

\begin{figure}[pos=t!]
	\centering
	\includegraphics[width=1\textwidth]{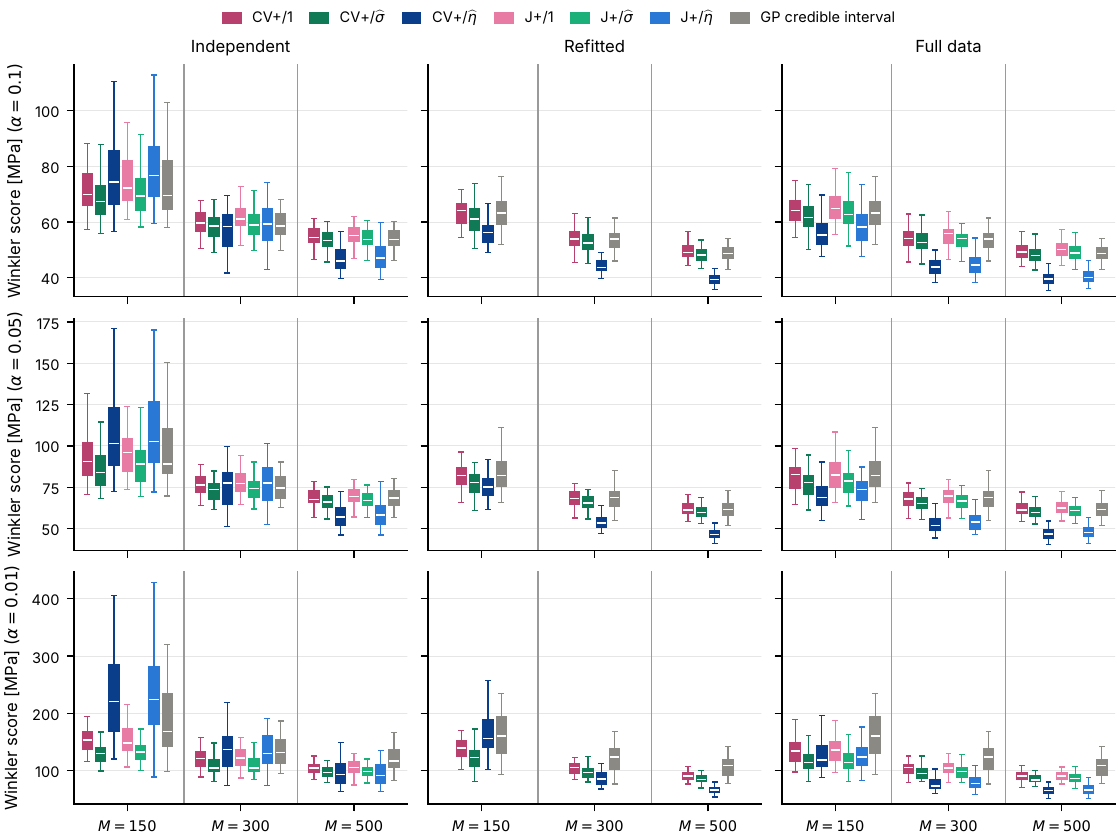}
	\caption{Winkler score (in MPa) for the von Mises stress of Motor~C over $50$ repetitions, for the significance levels $\alpha = 0.1$ (top), $0.05$ (middle), and $0.01$ (bottom), the independent (left), refitted (middle), and full-data (right) settings, and the training dataset sizes $M \in \{150, 300, 500\}$. In the refitted setting, the J+ variants are omitted due to their impractical computational cost.}
	\label{fig:wk-box-C}
\end{figure}

\begin{figure}[pos=t!]
	\centering
	\includegraphics[width=1\textwidth]{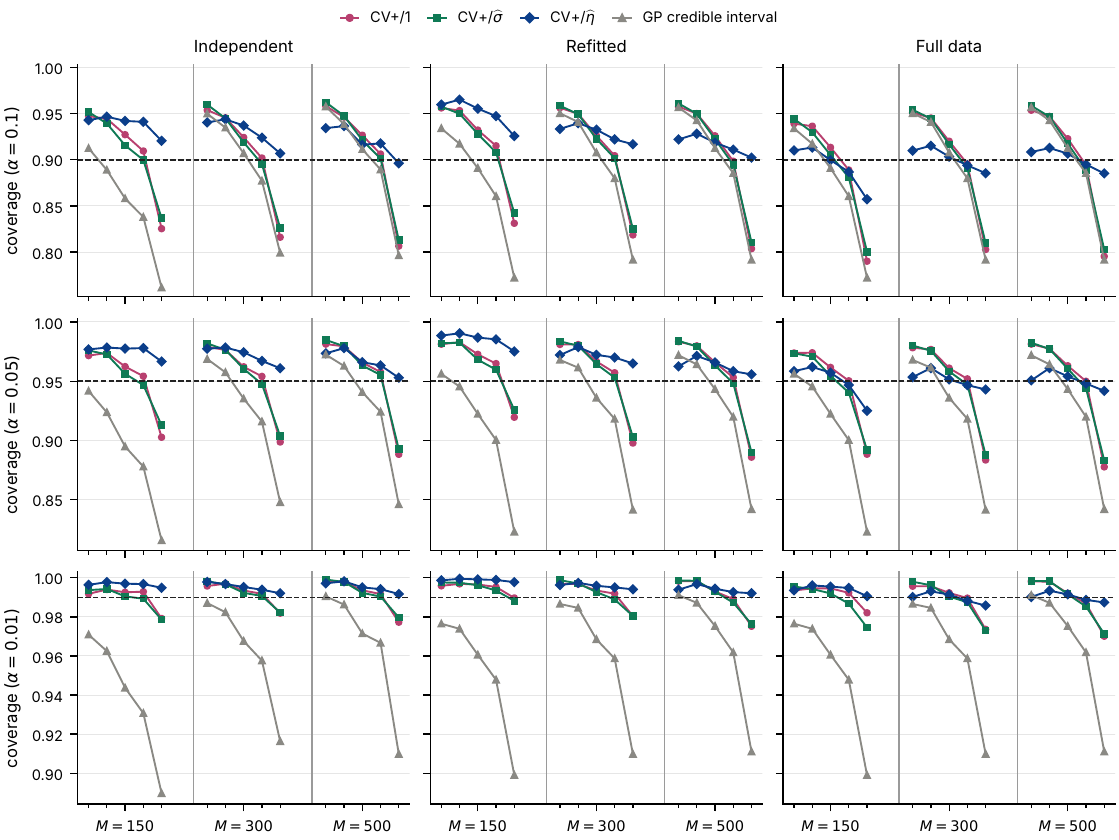}
	\caption{Coverage per quintile $Q_1, \dots, Q_5$ of the true von Mises stress of Motor~C (from left to right within each training dataset size $M \in \{150, 300, 500\}$), averaged over $50$ repetitions, for the significance levels $\alpha = 0.1$ (top), $0.05$ (middle), and $0.01$ (bottom) and the independent (left), refitted (middle), and full-data (right) settings. The J+ variants behave similarly to their CV+ counterparts and are omitted for clarity.}
	\label{fig:local-C}
\end{figure}

The empirical coverage and interval efficiency results for Motor~B and Motor~C are presented in Figures~\ref{fig:cov-box-B}--\ref{fig:local-B} and Figures~\ref{fig:cov-box-C}--\ref{fig:local-C}, respectively.
Compared to the results presented in Section~\ref{sec:galfer-coverage} for Motor~A, the efficiency gain of the learned scale function $\widehat{\eta}$ is even larger for Motor~B and comparable for Motor~C.
Another difference is that, for Motor~B, the intervals that are not scaled by $\widehat{\eta}$ undercover the designs with the lowest instead of the highest von Mises stresses.
Otherwise, the results of all three motors follow a similar qualitative pattern.

\section{Design screening results for Motor~B}
\label{app:screeningB}
\begin{table}[pos=t!]
	\caption{Design screening of Motor~B against the limit $\text{VM} \leq 455\,\text{MPa}$: share of undecided test designs, miss rate, i.e., share of the infeasible test designs that are wrongly admitted, and share of the feasible test designs that are wrongly rejected (in \%, pooled over $50$ repetitions), for the three hyperparameter estimation settings, the training dataset sizes $M \in \{150, 300, 500\}$, and the significance levels $\alpha \in \{0.1, 0.05, 0.01\}$. The \gls{gp} mean admits or rejects every design and does not depend on $\alpha$. In the refitted setting, the \gls{gp} credible interval and the \gls{gp} mean coincide with the full-data setting. The J+ variants are omitted, as they are computationally impractical in the refitted setting and yield results similar to their CV+ counterparts in the independent and full-data settings.}
	\label{tab:screening-B}
	\centering
	\footnotesize
	\setlength{\tabcolsep}{4pt}
	\begin{tabular}{@{}llccccccccc@{}}
		\toprule
		& & \multicolumn{3}{c}{Independent} & \multicolumn{3}{c}{Refitted} & \multicolumn{3}{c}{Full data} \\
		\cmidrule(lr){3-5} \cmidrule(lr){6-8} \cmidrule(l){9-11}
		$M$ & Variant & $\alpha = 0.1$ & $0.05$ & $0.01$ & $\alpha = 0.1$ & $0.05$ & $0.01$ & $\alpha = 0.1$ & $0.05$ & $0.01$ \\
		\midrule
		\multicolumn{11}{@{}l}{\emph{Wrongly admitted infeasible designs (miss rate) [\%]}} \\
		\midrule
		\multirow{5}{*}{$150$} & CV+/$1$ & $0.08$ & $0.05$ & $0.03$ & $0.10$ & $0.10$ & $0.02$ & $0.11$ & $0.10$ & $0.06$ \\
		& CV+/$\widehat{\sigma}$ & $0.06$ & $0.04$ & $0.01$ & $0.10$ & $0.09$ & $0.01$ & $0.11$ & $0.10$ & $0.03$ \\
		& CV+/$\widehat{\eta}$ & $0.07$ & $0.02$ & $0.00$ & $0.12$ & $0.05$ & $0.00$ & $0.20$ & $0.11$ & $0.03$ \\
		& \gls{gp} credible interval & $0.12$ & $0.08$ & $0.05$ & $0.12$ & $0.11$ & $0.10$ & $0.12$ & $0.11$ & $0.10$ \\
		& \gls{gp} mean & \multicolumn{3}{c}{$3.4$} & \multicolumn{3}{c}{$2.6$} & \multicolumn{3}{c}{$2.6$} \\
		\cmidrule(l){2-11}
		\multirow{5}{*}{$300$} & CV+/$1$ & $0.10$ & $0.09$ & $0.03$ & $0.11$ & $0.10$ & $0.08$ & $0.11$ & $0.11$ & $0.09$ \\
		& CV+/$\widehat{\sigma}$ & $0.09$ & $0.08$ & $0.02$ & $0.11$ & $0.10$ & $0.08$ & $0.11$ & $0.10$ & $0.08$ \\
		& CV+/$\widehat{\eta}$ & $0.14$ & $0.05$ & $0.01$ & $0.14$ & $0.08$ & $0.01$ & $0.17$ & $0.11$ & $0.03$ \\
		& \gls{gp} credible interval & $0.11$ & $0.10$ & $0.08$ & $0.11$ & $0.11$ & $0.10$ & $0.11$ & $0.11$ & $0.10$ \\
		& \gls{gp} mean & \multicolumn{3}{c}{$2.7$} & \multicolumn{3}{c}{$2.2$} & \multicolumn{3}{c}{$2.2$} \\
		\cmidrule(l){2-11}
		\multirow{5}{*}{$500$} & CV+/$1$ & $0.10$ & $0.10$ & $0.08$ & $0.10$ & $0.10$ & $0.09$ & $0.10$ & $0.10$ & $0.09$ \\
		& CV+/$\widehat{\sigma}$ & $0.10$ & $0.10$ & $0.07$ & $0.10$ & $0.10$ & $0.09$ & $0.10$ & $0.10$ & $0.09$ \\
		& CV+/$\widehat{\eta}$ & $0.12$ & $0.04$ & $0.01$ & $0.14$ & $0.08$ & $0.04$ & $0.15$ & $0.09$ & $0.05$ \\
		& \gls{gp} credible interval & $0.10$ & $0.10$ & $0.10$ & $0.10$ & $0.10$ & $0.10$ & $0.10$ & $0.10$ & $0.10$ \\
		& \gls{gp} mean & \multicolumn{3}{c}{$2.2$} & \multicolumn{3}{c}{$2.3$} & \multicolumn{3}{c}{$2.3$} \\
		\midrule
		\multicolumn{11}{@{}l}{\emph{Wrongly rejected feasible designs [\%]}} \\
		\midrule
		\multirow{5}{*}{$150$} & CV+/$1$ & $0.01$ & $0.00$ & $0.00$ & $0.01$ & $0.00$ & $0.00$ & $0.01$ & $0.00$ & $0.00$ \\
		& CV+/$\widehat{\sigma}$ & $0.00$ & $0.00$ & $0.00$ & $0.01$ & $0.00$ & $0.00$ & $0.01$ & $0.00$ & $0.00$ \\
		& CV+/$\widehat{\eta}$ & $0.03$ & $0.00$ & $0.00$ & $0.02$ & $0.00$ & $0.00$ & $0.04$ & $0.01$ & $0.00$ \\
		& \gls{gp} credible interval & $0.01$ & $0.00$ & $0.00$ & $0.01$ & $0.00$ & $0.00$ & $0.01$ & $0.00$ & $0.00$ \\
		& \gls{gp} mean & \multicolumn{3}{c}{$1.8$} & \multicolumn{3}{c}{$1.3$} & \multicolumn{3}{c}{$1.3$} \\
		\cmidrule(l){2-11}
		\multirow{5}{*}{$300$} & CV+/$1$ & $0.01$ & $0.00$ & $0.00$ & $0.00$ & $0.00$ & $0.00$ & $0.00$ & $0.00$ & $0.00$ \\
		& CV+/$\widehat{\sigma}$ & $0.00$ & $0.00$ & $0.00$ & $0.00$ & $0.00$ & $0.00$ & $0.00$ & $0.00$ & $0.00$ \\
		& CV+/$\widehat{\eta}$ & $0.02$ & $0.00$ & $0.00$ & $0.01$ & $0.00$ & $0.00$ & $0.03$ & $0.01$ & $0.00$ \\
		& \gls{gp} credible interval & $0.01$ & $0.00$ & $0.00$ & $0.00$ & $0.00$ & $0.00$ & $0.00$ & $0.00$ & $0.00$ \\
		& \gls{gp} mean & \multicolumn{3}{c}{$1.3$} & \multicolumn{3}{c}{$0.9$} & \multicolumn{3}{c}{$0.9$} \\
		\cmidrule(l){2-11}
		\multirow{5}{*}{$500$} & CV+/$1$ & $0.00$ & $0.00$ & $0.00$ & $0.00$ & $0.00$ & $0.00$ & $0.00$ & $0.00$ & $0.00$ \\
		& CV+/$\widehat{\sigma}$ & $0.00$ & $0.00$ & $0.00$ & $0.00$ & $0.00$ & $0.00$ & $0.00$ & $0.00$ & $0.00$ \\
		& CV+/$\widehat{\eta}$ & $0.02$ & $0.00$ & $0.00$ & $0.03$ & $0.01$ & $0.00$ & $0.03$ & $0.02$ & $0.00$ \\
		& \gls{gp} credible interval & $0.00$ & $0.00$ & $0.00$ & $0.00$ & $0.00$ & $0.00$ & $0.00$ & $0.00$ & $0.00$ \\
		& \gls{gp} mean & \multicolumn{3}{c}{$1.0$} & \multicolumn{3}{c}{$0.9$} & \multicolumn{3}{c}{$0.9$} \\
		\midrule
		\multicolumn{11}{@{}l}{\emph{Undecided designs [\%]}} \\
		\midrule
		\multirow{4}{*}{$150$} & CV+/$1$ & $20.3$ & $26.9$ & $43.4$ & $16.4$ & $23.6$ & $39.8$ & $14.3$ & $20.5$ & $33.8$ \\
		& CV+/$\widehat{\sigma}$ & $19.6$ & $27.3$ & $46.5$ & $15.8$ & $23.1$ & $40.7$ & $13.8$ & $19.9$ & $33.1$ \\
		& CV+/$\widehat{\eta}$ & $23.7$ & $36.4$ & $68.9$ & $11.7$ & $18.3$ & $54.3$ & $9.1$ & $12.5$ & $27.5$ \\
		& \gls{gp} credible interval & $16.0$ & $19.1$ & $24.8$ & $13.4$ & $16.1$ & $21.0$ & $13.4$ & $16.1$ & $21.0$ \\
		\cmidrule(l){2-11}
		\multirow{4}{*}{$300$} & CV+/$1$ & $15.4$ & $22.3$ & $35.3$ & $12.8$ & $18.9$ & $30.9$ & $12.0$ & $17.6$ & $28.6$ \\
		& CV+/$\widehat{\sigma}$ & $15.0$ & $21.6$ & $34.5$ & $12.4$ & $18.5$ & $30.7$ & $11.5$ & $17.4$ & $28.2$ \\
		& CV+/$\widehat{\eta}$ & $12.3$ & $18.3$ & $43.9$ & $7.9$ & $10.5$ & $21.2$ & $7.2$ & $9.2$ & $15.8$ \\
		& \gls{gp} credible interval & $13.9$ & $16.8$ & $22.0$ & $11.8$ & $14.3$ & $19.0$ & $11.8$ & $14.3$ & $19.0$ \\
		\cmidrule(l){2-11}
		\multirow{4}{*}{$500$} & CV+/$1$ & $13.2$ & $19.6$ & $31.9$ & $11.1$ & $16.2$ & $27.6$ & $10.7$ & $15.5$ & $26.7$ \\
		& CV+/$\widehat{\sigma}$ & $12.9$ & $19.5$ & $31.2$ & $10.8$ & $16.0$ & $27.4$ & $10.5$ & $15.5$ & $26.4$ \\
		& CV+/$\widehat{\eta}$ & $8.0$ & $11.0$ & $21.9$ & $6.6$ & $8.4$ & $14.5$ & $6.4$ & $8.0$ & $12.8$ \\
		& \gls{gp} credible interval & $13.0$ & $15.7$ & $20.5$ & $11.0$ & $13.3$ & $17.8$ & $11.0$ & $13.3$ & $17.8$ \\
		\bottomrule
	\end{tabular}
\end{table}

Table~\ref{tab:screening-B} lists the design screening results for Motor~B, using the same metrics as in Section~\ref{sec:galfer-screening}.
Motor~B poses a different screening problem than Motor~A.
About $30\,\%$ of its designs are infeasible, the design limit lies within $Q_4$, and all designs in $Q_5$ violate the limit by a wide margin.
Moreover, the surrogate errors are largest for the low-stress designs, far from the limit, such that the intervals not scaled by $\widehat{\eta}$, including the \gls{gp} credible intervals, are overly conservative for the designs near the limit (see Figure~\ref{fig:local-B}).

Consequently, screening risk is not the primary concern for Motor~B.
The \gls{gp} mean alone still wrongly admits $2.2$ to $3.4\,\%$ of the infeasible designs and wrongly rejects $0.9$ to $1.8\,\%$ of the feasible designs.
In comparison, all prediction intervals, including the \gls{gp} credible intervals, attain miss rates of at most $0.2\,\%$ and reject at most $0.04\,\%$ of the feasible designs.
The main difference therefore lies in the share of undecided designs.
As was the case with Motor~A, CV+/$\widehat{\eta}$ leaves more designs undecided than CV+/$1$ and CV+/$\widehat{\sigma}$ for $M=150$ in the independent setting, as well as for $\alpha=0.01$ with $M=150$ in the refitted setting and $M=300$ in the independent setting.
However, in this case, CV+/$\widehat{\eta}$ typically results in fewer undecided designs for $M \geq 300$ compared to CV+/$1$ and CV+/$\widehat{\sigma}$.
This is because $\widehat{\eta}$ reflects the small surrogate errors near the limit. 
Hence, CV+/$\widehat{\eta}$ narrows the corresponding intervals.
Since the undercoverage of the \gls{gp} credible intervals concerns mainly the low-stress designs far from the design limit, they also screen reliably and generally leave fewer designs undecided than CV+/$1$ and CV+/$\widehat{\sigma}$.
For $M \geq 300$, they even leave fewer designs undecided than CV+/$\widehat{\eta}$ in a few cases, namely, for $M=300$ with $\alpha \in \{0.05, 0.01\}$ and $M=500$ with $\alpha=0.01$ in the independent setting, as well as for $M=300$ with $\alpha=0.01$ in the refitted setting.

\bibliographystyle{elsarticle-num}
\bibliography{references}

\end{document}